\ifdefined\pdfminorversion\pdfminorversion=7\fi
\documentclass[final,5p,times]{elsarticle}

\usepackage{amsmath,amssymb}
\usepackage{pifont}
\usepackage{booktabs}
\usepackage{graphicx}
\usepackage{array}
\usepackage{tabularx}
\usepackage{xcolor}
\usepackage{hyperref}
\usepackage{float}
\usepackage{algorithm}
\usepackage{algpseudocode}
\usepackage{stfloats}
\usepackage{placeins}
\usepackage{needspace}
\usepackage{multicol}
\usepackage{url}
\newcommand{\revision}[1]{#1}
\newsavebox{\manuscripttablebox}
\hypersetup{hidelinks,hypertexnames=false,pdfauthor={Tinghan Xu, Feng Liang, Naifu Jiang, Peikai Chen, Michael KT To, Yong Hu}}

\journal{Information Fusion}

\begin{document}

\begin{frontmatter}

\title{From Evidence Conflict to Self-Correction in Multimodal Diagnostic Agents}

\author[1,3,4]{Tinghan Xu\fnref{fn1}}
\ead{tinghan@connect.hku.hk}
\author[2]{Feng Liang\fnref{fn1}}
\ead{fliang@smbu.edu.cn}
\author[3]{Naifu Jiang}
\ead{nf.jiang@siat.ac.cn}
\author[1]{Peikai Chen}
\ead{pkchen@hku-szh.org}
\author[1,4]{Michael KT To}
\ead{duqj@hku-szh.org}
\author[1,3,4]{Yong Hu\corref{cor1}}
\ead{yhud@hku.hk}
\fntext[fn1]{These authors contributed equally.}
\cortext[cor1]{Corresponding author is Yong Hu.}
\address[1]{The University of Hong Kong-Shenzhen Hospital, Shenzhen, Guangdong, 518055, China}
\address[2]{Shenzhen MSU-BIT University, Shenzhen, Guangdong, 518055, China}
\address[3]{Shenzhen Institute of Advanced Technology (SIAT), Chinese Academy of Sciences (CAS), Shenzhen, Guangdong, 518055, China}
\address[4]{Shenzhen Clinical Research Center for Rare Diseases, Shenzhen 518053, China}

\begin{abstract}
\revision{Repeated readings of the same medical image or measurement can favor different diagnoses. Averaging the readings yields a single score but obscures which interpretation could change the decision.}

\revision{We introduce Dual-Stage Expert Review (DSER) for multimodal diagnostic agents. BASE fuses image readings, structured measurements, and specialist predictions while retaining each interpretation. The InHoC expert checks conflicting readings against their source before fusion. After fusion, the PostHoC expert identifies the fewest source changes needed for each competing diagnosis to take the lead. It applies a revision only when the evidence supports the alternative.}

\revision{We evaluated DSER on 1,819 images in three paired runs with fixed BASE evidence. Both reviews improved the task score in every run. Across runs, DSER achieved an average glaucoma F1 of 0.717 on REFUGE2, macro-F1 of 0.761 on BUSI, and accuracy of 0.809 on HAM10000. These scores exceeded the strongest individual source on each task. InHoC contributed the larger gain on REFUGE2, whereas PostHoC contributed the larger gain on BUSI and HAM10000. Across the three runs, PostHoC corrected 278 wrong decisions, 231 by revising a single source.}
\end{abstract}

\begin{keyword}
Information fusion \sep Multimodal agents \sep Evidence conflict \sep Self-correction \sep Counterfactual review \sep Medical image analysis
\end{keyword}

\end{frontmatter}

\section{Introduction}
\label{sec:introduction}

\revision{Medical artificial intelligence is moving beyond individual prediction models toward systems that coordinate reasoning, evidence acquisition, and tool use. Medical foundation models support transfer across tasks and data types, while tool-using agents combine observations through successive reasoning steps \cite{moor2023generalist,qiu2024agentic}. In diagnosis, visual findings, anatomical measurements, and specialist predictions offer complementary perspectives on the same case. Bringing these perspectives together can give an agent a broader basis for its conclusion, while reliability depends on how each source is interpreted along the way.}

\revision{Acquiring evidence and interpreting it are distinct steps. An anatomical measurement describes a structure, while an interpretation determines what that structure implies for a diagnosis. A specialist score indicates a model's class preference and must be considered alongside observed findings. A visual interpretation links image features to a candidate diagnosis. Fusion combines these interpretations, so an error in any of them can affect the final conclusion. Keeping each interpretation linked to its source observation makes the reasoning behind a diagnosis available for review \cite{wang2026medagentpro}.}

Repeated assessments of the same image or tool output can disagree about what is observed and which diagnosis it supports. One reading may treat a finding as disease-specific, while another regards it as nonspecific or attributes it to a different structure. When an incorrect interpretation becomes a premise for subsequent reasoning, the error can propagate into the final diagnosis \cite{kim2025medicalhallucinations,ding2026medbench}. Repeated sampling exposes these alternatives, but averaging them into a single source score can hide the underlying conflict. The challenge is to use disagreement to identify what needs review and improve the decision.

Uncertainty quantification characterizes predictive reliability \cite{begoli2019need,abdar2021uncertainty}. For evidence fusion, a further question is which interpretation needs review and whether revising it could change the diagnosis. Answering this question requires checking a disputed interpretation against its source evidence and tracing its effect on the fused decision.

Evidence fusion creates two complementary opportunities for review. Before fusion, disagreement among readings of the same source identifies a specific interpretation to check. Resolving the conflict refines the source's contribution. After fusion, review can focus on the winning diagnosis, its challengers, and the support gaps between them. The question is which source revisions could overturn the winner and whether the evidence justifies those revisions. Existing agentic approaches use tool feedback, reflection, and specialist discussion to revisit reasoning \cite{gou2023critic,liu2026dermagent,chen2026mdteamgpt}. We connect source-level interpretation review with decision-level assessment, linking disputed evidence to its consequence for the final diagnosis.

We introduce Dual-Stage Expert Review (DSER) for multimodal evidence fusion. BASE constructs and fuses the initial evidence representation while retaining each source interpretation. Before fusion is finalized, the InHoC expert reviews conflicting interpretations from the same source against the original observation and updates their support when warranted. After fusion, the PostHoC expert examines competing diagnoses and identifies the smallest set of recorded source revisions that would allow a challenger to take the lead. This set defines a counterfactual path. The expert applies the revisions only when the evidence supports them.

We organize the evidence around diagnostic hypotheses (DHs), evidence sources (ESs), and ES candidates (CAs). A DH is a candidate diagnosis, an ES provides an image or tool-derived observations, and a CA is one sampled interpretation of that source. BASE preserves these interpretations and combines their source supports into an initial diagnosis.

\begin{figure*}[t]
    \centering
    \includegraphics[width=\textwidth]{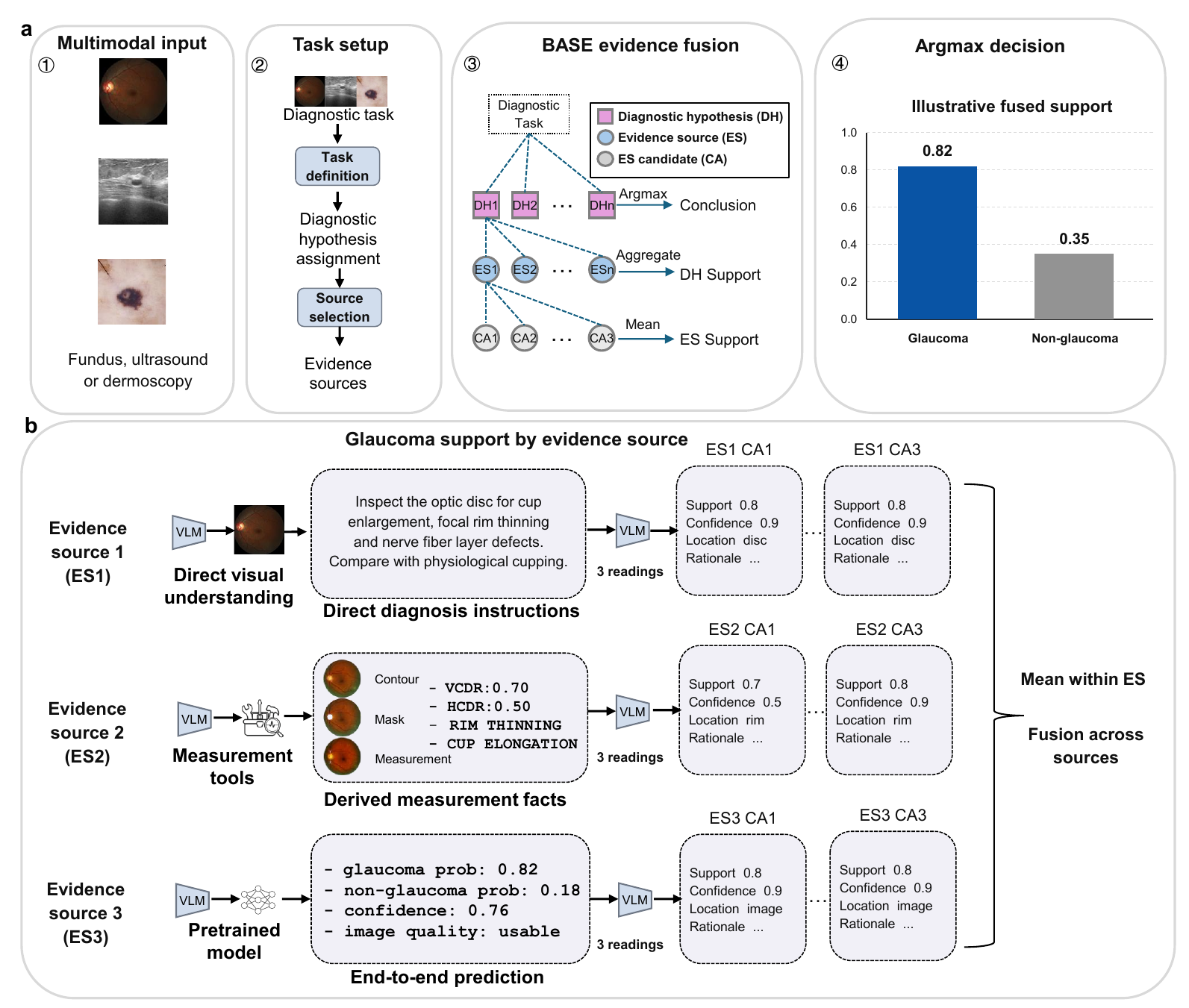}
    \caption{Evidence construction and fusion in BASE. \textbf{(a) From observations to a diagnosis.} The agent evaluates the diagnostic hypotheses (DHs) using each evidence source (ES). The argmax selects glaucoma because its illustrative fused support (0.82) exceeds that of non-glaucoma (0.35). \textbf{(b) Reading a fundus image.} This separate illustration shows glaucoma support for two of three ES candidates (CAs) per source. Each CA assesses every DH. BASE averages supports within each source, then across sources.}
    \label{fig:overview}
\end{figure*}

Figure~\ref{fig:overview}(a) shows how BASE combines support from different evidence sources to select a diagnosis. Figure~\ref{fig:overview}(b) illustrates how a fundus image, anatomical measurements, and a specialist prediction can support the same diagnosis for different reasons. Figure~\ref{fig:review-workflow} shows how InHoC and PostHoC use the retained interpretations before and after fusion.

\Needspace{5\baselineskip}
Our contributions concern the representation, review, and evaluation of fused evidence.
\begin{enumerate}
    \item \revision{We represent each source by its current support for competing diagnoses and a history of alternative readings. This lets an agent revisit a source after fusion without collecting new observations.}
    \item \revision{We connect two review decisions through this history. InHoC identifies conflicts within a source. PostHoC searches for the fewest source changes that would reverse a decision and checks whether the evidence warrants that reversal.}
    \item Across three paired runs, DSER improves on BASE by 9.502 percentage points in glaucoma F1 on REFUGE2, 5.264 in macro-F1 on BUSI, and 14.189 in accuracy on HAM10000. Of 453 images misclassified by BASE, 145 receive the correct final diagnosis in every run.
\end{enumerate}

\Needspace{7\baselineskip}
\section{Related Work}
\label{sec:related-work}

\subsection{Medical vision--language models and diagnostic agents}

Medical vision--language models link visual findings to biomedical concepts \cite{moor2023generalist,zhang2023biomedclip} and answer questions about images \cite{li2023llavamed}. Domain-specific encoders capture structures in fundus photographs \cite{zhou2023retfound} and skin lesions \cite{yan2025panderm}. Segmentation models locate anatomical regions for measurement \cite{ma2024medsam}.

Diagnostic agents combine reasoning with tool use to decide which observations to acquire and how to interpret them \cite{qiu2024agentic,yao2023react}. Medical agents learn to select tools \cite{li2024mmedagent}, organize ultrasound findings \cite{zhu2026ultrasoundagents}, and relate observations through graphs \cite{liu2026magic}.

Our closest agent baselines differ in how they reconcile evidence. MedAgent-Pro~\cite{wang2026medagentpro} uses guideline-informed planning to combine measurements with visual assessments. MDTeamGPT~\cite{chen2026mdteamgpt} summarizes differences between specialist opinions and checks for convergence. In dermatology, DermAgent~\cite{liu2026dermagent} revisits its reasoning through tool-based reflection. DSER retains alternative readings for each source so that the agent can identify which changes would overturn the fused decision.

\subsection{Uncertainty quantification in agentic diagnostic systems}

Uncertainty quantification characterizes predictive reliability through calibration \cite{guo2017calibration}, variability across models or parameters \cite{lakshminarayanan2017ensembles,kendall2017uncertainties}, and risk-based deferral \cite{chow1970reject}. Distribution-shift studies and personalized uncertainty further examine how reliability depends on the evaluation setting and individual case \cite{ovadia2019trust,chakraborti2025personalized}. Together, these perspectives support uncertainty-aware medical prediction \cite{begoli2019need,abdar2021uncertainty}.

In agentic workflows, repeated sampling exposes variation in how an agent interprets evidence. Self-consistency~\cite{wang2023selfconsistency} aggregates answers across sampled reasoning paths. MedBench v5~\cite{ding2026medbench} evaluates process stability, contradiction handling, and hallucination propagation.

For a fusion system, the consequence of disagreement depends on the other sources. A disputed interpretation can leave the diagnostic ranking unchanged. We therefore use disagreement to trigger local review and test the effect of a proposed revision against the fused support margin.

\subsection{\revision{Evidence review for information fusion}}

\revision{Information fusion combines complementary, redundant, or conflicting observations \cite{hall1997multisensor,khaleghi2013multisensor}. Classifier combination and ensemble-diversity research examine how multiple predictions contribute to collective performance \cite{kittler1998combining,kuncheva2003diversity}. Multimodal fusion addresses representation, alignment, and source relationships \cite{lahat2015multimodal,baltrusaitis2019multimodal,zhao2024deepfusion}, with medical applications combining images, text, measurements, and specialist predictions \cite{salvi2024multimodality}.}

\revision{Evidence grounding examines whether a claim is supported by its source. Hallucination studies characterize unsupported generation and its implications for general and medical reasoning \cite{ji2023hallucination,huang2023llmhallucination,kim2025medicalhallucinations}. Corrective methods turn feedback into revision. Self-Refine \cite{madaan2023selfrefine} iteratively improves outputs, Reflexion \cite{shinn2023reflexion} retains feedback for subsequent attempts, and CRITIC \cite{gou2023critic} supports critique with external tools.}

Evidence fusion poses a further question for corrective methods. Which observations would have to be interpreted differently for a competing diagnosis to win? DSER retains complete source readings and searches for a minimal revision among them. This makes the change in the fused ranking traceable to the particular readings that produced it.

\section{Method}
\label{sec:method}

A diagnostic agent must decide which conflicting interpretations to revise and how a revision would affect the final diagnosis. BASE records each interpretation and combines the evidence to form an initial decision (Fig.~\ref{fig:overview}). The two model-based experts intervene at different points in this computation (Fig.~\ref{fig:review-workflow}, panel~1). InHoC resolves conflicts within a source before re-fusion. PostHoC tests whether a rival diagnosis can win by revising the fewest sources and checks whether the observations justify that change.

\paragraph{\revision{Notation}}
\revision{For a case $x$, let $\mathcal H$ be the set of diagnostic hypotheses (DHs), with $D=|\mathcal H|\ge2$. Let $S$ denote the number of evidence sources (ESs) and $K$ the number of candidates (CAs) sampled per source.} Indices $s$, $k$, and $h$ refer to a source, a candidate, and a hypothesis, respectively. Let $E=\{E_s\}_{s=1}^S$ denote the original observations, comprising the image and tool outputs associated with each source, and $A=\{A_s\}_{s=1}^S$ the histories of the $K$ candidate interpretations from each source. The vector $\mathbf a_{sk}=(a_{sk}(h))_{h\in\mathcal H}$ contains a CA's supports. At stage $t\in\{B,I,P\}$, $\mathbf u_s^t$ denotes the active source vector, $z^t(h)$ the fused support, and $w_t$ the winning DH. Superscripts $B$, $I$, and $P$ identify BASE, InHoC, and PostHoC.

\subsection{Representing source evidence}

\revision{The agent selects a DH from the task-specific set $\mathcal H$. The task-level setup in Fig.~\ref{fig:overview} specifies the ESs and their associated images or tool outputs. Repeated interpretation of each ES produces $K$ CAs, each assigning support to every DH. Retaining these readings exposes variation within and across sources.}

One model call produces one CA covering all DHs. For each DH it returns support $a_{sk}(h)\in[0,1]$, confidence in the interpretation, and a rationale. The source record links the reading to the image, region, or measurement under review. A support of 0 indicates strong evidence against the DH, 0.5 is neutral, and 1 indicates strong support. The scores need not sum to one. We retain each reading separately from the active vector so that a later review can recover it.

\subsection{BASE: two-level evidence fusion}

\revision{BASE combines repeated interpretations within each source before integrating evidence across sources. Averaging the CAs summarizes a source's sampled assessments, while equal weighting across sources gives each evidence channel one contribution to the decision. The two-level fusion is}
\begin{equation}
\begin{aligned}
u_s^{B}(h)&=\frac{1}{K}\sum_{k=1}^{K}a_{sk}(h),\\
z^{B}(h)&=\frac{1}{S}\sum_{s=1}^{S}u_s^{B}(h),\qquad
w_B=\operatorname*{arg\,max}_{h\in\mathcal H}z^{B}(h).
\end{aligned}
\label{eq:base}
\end{equation}
Ties in BASE and InHoC follow a fixed hypothesis order.

\subsection{InHoC: conflict resolution before fusion}
\label{sec:inhoc}

\begin{figure*}[t]
\centering
\includegraphics[width=\textwidth]{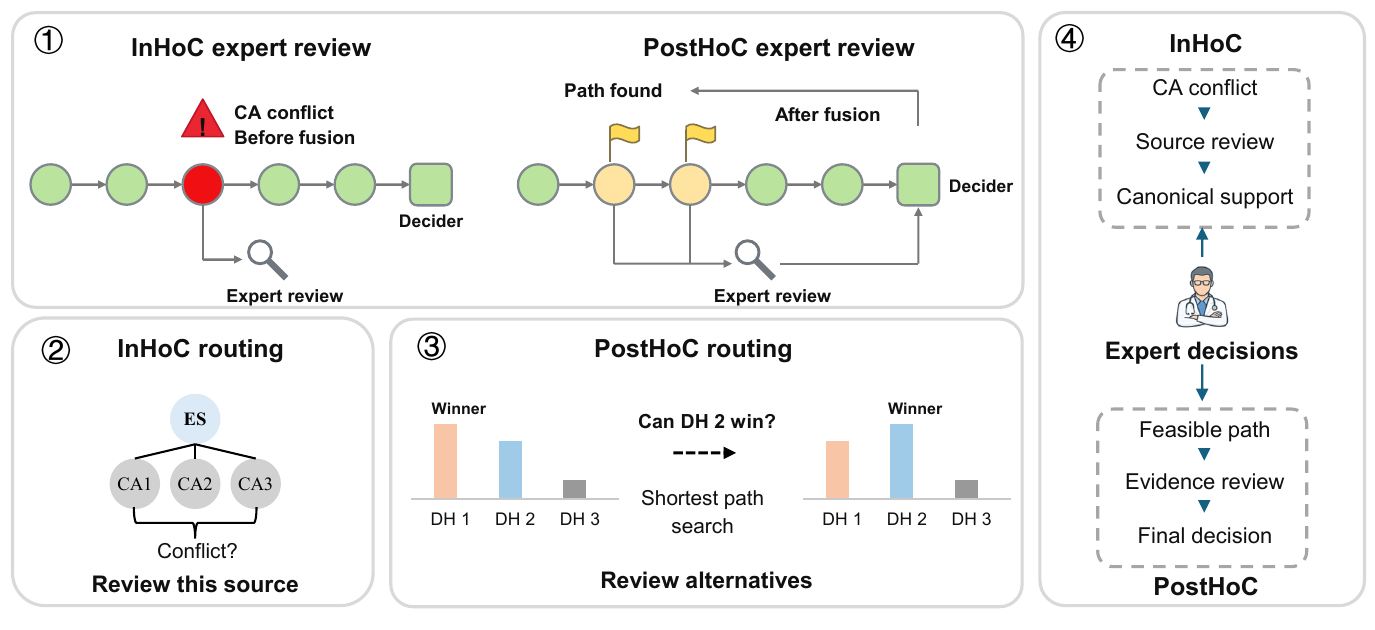}
\caption{Dual-stage expert review. \textbf{(1) Timing.} Green nodes show the BASE workflow. InHoC intervenes at a disputed source, while PostHoC starts from the fused decision. \textbf{(2) InHoC routing.} A difference in CA leader sets triggers review of one ES. \textbf{(3) PostHoC routing.} A competing DH enters review if a recorded revision can make it the unique winner. \textbf{(4) Expert decisions.} InHoC returns one support vector for the source. PostHoC retains the winner or executes a shortest path to the selected alternative.}
\label{fig:review-workflow}
\end{figure*}

\subsubsection{Source-internal trigger}

As illustrated in Fig.~\ref{fig:review-workflow} (panel~2), InHoC targets variation in a source's preferred diagnosis. Comparing complete sets of leaders captures ties as well as competing preferences. For each CA, define
\begin{equation}
T_{sk}=\{h\in\mathcal H:a_{sk}(h)=\max_{g\in\mathcal H}a_{sk}(g)\}.
\end{equation}
The conflicted-source set is $\mathcal C=\{s:\exists k,\ell,\ T_{sk}\ne T_{s\ell}\}$. Thus InHoC reviews a source when repeated interpretations disagree about its leading DHs, including tied leaders. This trigger is local to each source and precedes the computation of the fused decision margin.

\subsubsection{\revision{Joint adjudication within a source}}

\revision{For each routed source, the reviewer first identifies the premise behind the conflicting preferences. Support and confidence describe the changing assessment, while location and rationale specify the observation or inference to examine against the original image and tool outputs.}

\revision{One call assesses all hypotheses using only source $s$ and its three readings. Confidence provides context. If the source itself reports a unique top class $j$ over the complete task label set, we preserve that classification by assigning 0.9 to $j$ and 0.1 to the others. This applies to the DermFM source on HAM10000.}

Otherwise, the reviewer scores each hypothesis on the scale $\{0.1,0.4,0.5,0.6,0.9\}$, using continuous scores on BUSI. If at least three hypotheses score 0.5 or higher and none exceeds 0.8, we set all scores for that source to 0.5. Otherwise, we round to the nearest grade, breaking ties toward 0.5. Let $g_s$ denote the resulting grades.

\revision{Write $I_s=\bigcap_k T_{sk}$ and $U_s=\bigcup_k T_{sk}$. Let $C_s$ hold if $I_s=\arg\max_h g_s(h)=\{j\}$ for some $j$ and $g_s(h)<0.5$ for every $h\notin U_s$. The canonical vector is}
\begin{equation}
\widetilde u_s(h)=
\begin{cases}
0.9,& C_s\text{ and }h=j,\\
0.1,& C_s\text{ and }h\ne j,\\
g_s(h),&\text{otherwise}.
\end{cases}
\label{eq:canonical}
\end{equation}
The common-leader rule sharpens a preference shared by the CAs and the reviewer. The active source state and fused support become
\begin{equation}
\begin{aligned}
u_s^I(h)&=
\begin{cases}
\widetilde u_s(h),&s\in\mathcal C,\\
u_s^B(h),&s\notin\mathcal C,
\end{cases}\\
z^I(h)&=\frac{1}{S}\sum_{s=1}^S u_s^I(h).
\end{aligned}
\label{eq:inhoc-fusion}
\end{equation}
The InHoC winner is $w_I=\operatorname*{arg\,max}_{h\in\mathcal H}z^I(h)$. Canonical vectors replace the conflicted source states, and PostHoC draws its alternatives from the preserved CA history. Algorithm~\ref{alg:inhoc} summarizes source-level adjudication.

\begin{algorithm}[t]
\caption{InHoC: source-level evidence adjudication}
\label{alg:inhoc}
\small
\begin{algorithmic}[1]
\Require Case $x$; DHs $\mathcal H$; original observations $E$; CA histories $A=\{A_s\}_{s=1}^S$; BASE vectors $\{\mathbf u_s^B\}$
\Ensure InHoC vectors $\{\mathbf u_s^I\}$, fused supports $z^I$, and winner $w_I$
\State Identify $\mathcal C=\{s:\exists k,\ell,\ T_{sk}\ne T_{s\ell}\}$
\State $\mathbf u_s^I\gets\mathbf u_s^B$ for every source $s$
\If{$\mathcal C\ne\varnothing$}
    \For{each source $s\in\mathcal C$}
        \State $g_s\gets\operatorname{Review}(E_s,A_s,\mathcal H)$
        \If{a complete native classification is available}
            \State Set $\widetilde{\mathbf u}_s$ to 0.9 for its leader and 0.1 elsewhere
        \ElsIf{$g_s$ is valid}
            \State Apply neutrality, grading and Eq.~\eqref{eq:canonical}
        \Else \State \textbf{continue} \EndIf
        \State $\mathbf u_s^I\gets\widetilde{\mathbf u}_s$
    \EndFor
\EndIf
\State Fuse $\{\mathbf u_s^I\}$ using Eq.~\eqref{eq:inhoc-fusion}
\State $w_I\gets\operatorname*{arg\,max}_{h\in\mathcal H}z^I(h)$
\State \Return $\{\mathbf u_s^I\}$, $z^I$, $w_I$; preserve $A$
\end{algorithmic}
\end{algorithm}

\subsection{PostHoC: margin-aware review after fusion}
\label{sec:posthoc}

\subsubsection{Minimal margin-crossing paths}

Figure~\ref{fig:review-workflow} (panel~3) illustrates how PostHoC tests whether a challenger can overtake the winner. Starting from the active InHoC state, the gap for challenger $c\ne w_I$ is
\begin{equation}
m(c)=z^I(w_I)-z^I(c).
\label{eq:margin}
\end{equation}
PostHoC asks whether a recorded source revision can cross this margin and make $c$ the unique winner.

For each source, PostHoC can retain $\mathbf u_s^I$, restore a historical CA, or withdraw the source's diagnostic direction. Withdrawal assigns the same mean support to every hypothesis:
\begin{equation}
n_s(h)=\frac{1}{D}\sum_{g\in\mathcal H}u_s^I(g),\qquad h\in\mathcal H.
\label{eq:withdraw}
\end{equation}
Withdrawal preserves the observation while neutralizing its diagnostic preference. The available source vectors are therefore
\begin{equation}
\mathcal V_s=\{\mathbf u_s^I,\mathbf a_{s1},\ldots,\mathbf a_{sK},\mathbf n_s\}.
\label{eq:source-options}
\end{equation}

A path $p\in\prod_{s=1}^S\mathcal V_s$ selects one whole vector $\mathbf u_s^p$ per source and gives $z^p(h)=S^{-1}\sum_{s=1}^S u_s^p(h)$. Writing $\delta_s^p(h)=u_s^p(h)-u_s^I(h)$ makes its effect on the margin explicit:
\begin{equation}
z^p(c)-z^p(w_I)
=-m(c)+\frac{1}{S}\sum_{s=1}^S
\bigl[\delta_s^p(c)-\delta_s^p(w_I)\bigr].
\label{eq:margin-change}
\end{equation}
The path overturns $w_I$ when its relative support movement exceeds the original margin. For a multiclass decision, $c$ must also outrank every other hypothesis. We therefore define its feasible paths as
\begin{equation}
\mathcal P_c=\bigl\{p\in\textstyle\prod_{s=1}^S\mathcal V_s:
z^p(c)>z^p(h)\ \ \forall h\in\mathcal H\setminus\{c\}\bigr\}.
\label{eq:strict-path}
\end{equation}
For each reachable challenger, we select the path with the fewest changed sources, followed by the smallest total support movement:
\begin{equation}
\begin{aligned}
p_c^*&=\operatorname*{arg\,min}_{p\in\mathcal P_c}^{\mathrm{lex}}
\bigl(e(p),d(p)\bigr),\\
e(p)&=\sum_{s=1}^S\mathbf 1[\mathbf u_s^p\ne\mathbf u_s^I],\\
d(p)&=\sum_{s=1}^S\sum_{h\in\mathcal H}|u_s^p(h)-u_s^I(h)|.
\end{aligned}
\label{eq:shortest}
\end{equation}
Here $\mathbf 1[\cdot]$ is the indicator function, and lexicographic minimization prioritizes $e(p)$ over $d(p)$. A fixed action order resolves equal-cost paths. A case enters review exactly when $\mathcal P_c$ is nonempty for at least one $c\ne w_I$. This defines margin sensitivity through an executable source revision.

\subsubsection{\revision{Corroborating a proposed diagnosis}}

A feasible path establishes that a revision is possible. The decision expert evaluates the evidence for the proposed diagnosis (Fig.~\ref{fig:review-workflow}, panel~4). The tasks share the path search and executor. Their proposal rules reflect the different instrument outputs, which provide a referral score, lesion-conditioned evidence, or a class ranking. Where a model check is required, two readings of the same inputs test corroboration.

\paragraph{Fundus photography}
\revision{A referral score of at least 0.75 with a flagged anatomical sign supports glaucoma. Reversing a glaucoma diagnosis requires a score below 0.5, two negative image-and-tool readings and glaucoma support below 0.9 in every active source. Otherwise the current diagnosis stands.}

\paragraph{Breast ultrasound}
\revision{Two readings compare lesion localization and morphology with the tool outputs. A normal proposal requires normal to be among the direct image source's leading hypotheses. Both readings must support a change.}

\paragraph{Dermoscopy}
\revision{DermFM supplies the default proposal. When its top class is feasible or already leads, a rank-blind reading compares it with nearby alternatives on the same photograph. Eligible alternatives are the incumbent or reachable image or structured source leaders within one standard deviation of the top cosine score, computed across classes. An alternative must appear in a rank-blind reading and either lead after InHoC or appear in an image-and-tool or feasible-class reading. We switch from DermFM's choice only if exactly one alternative meets these conditions and outranks it in the structured evidence before neutralization.}

\subsubsection{Evidence revision}

Let $h^*$ denote the selected hypothesis. If $h^*\ne w_I$ and $\mathcal P_{h^*}\ne\varnothing$, PostHoC executes $p_{h^*}^*$, sets $\mathbf u_s^P=\mathbf u_s^{p_{h^*}^*}$, and returns $w_P=h^*$. Otherwise it retains the InHoC state and winner. The expert selects the diagnosis, and the recorded path specifies the source revisions needed to produce it. Algorithm~\ref{alg:posthoc} summarizes PostHoC review and execution.

\begin{algorithm}[t]
\caption{PostHoC: margin-aware counterfactual review}
\label{alg:posthoc}
\small
\begin{algorithmic}[1]
\Require Case $x$; DHs $\mathcal H$; observations $E$; CA histories $A$; InHoC vectors $\{\mathbf u_s^I\}$, supports $z^I$, and winner $w_I$
\Ensure PostHoC vectors $\{\mathbf u_s^P\}$, winner $w_P$, and accepted path
\State Construct source options $\{\mathcal V_s\}$ using Eq.~\eqref{eq:source-options}
\State Enumerate combinations to find $\mathcal P_c$ for every $c\ne w_I$ using Eq.~\eqref{eq:strict-path}
\State $\mathcal R\gets\{c\ne w_I:\mathcal P_c\ne\varnothing\}$
\State Retain the shortest $p_c^*$ for each $c\in\mathcal R$ using Eq.~\eqref{eq:shortest}
\State $\mathbf u_s^P\gets\mathbf u_s^I$ for each $s$; $w_P\gets w_I$
\State Accepted path $\gets\varnothing$
\If{$\mathcal R\ne\varnothing$}
    \State $h^*\gets\operatorname{Propose}(x,E,\{\mathbf u_s^I\},w_I,\mathcal R)$
    \If{$h^*\notin\{w_I\}\cup\mathcal R$}
        \State $h^*\gets w_I$
    \EndIf
    \If{$h^*\in\mathcal R$}
        \State Execute $p_{h^*}^*$ to obtain $\{\mathbf u_s^P\}$; $w_P\gets h^*$
        \State Accepted path $\gets p_{h^*}^*$
    \EndIf
\EndIf
\State \Return $\{\mathbf u_s^P\}$, $w_P$, accepted path
\end{algorithmic}
\end{algorithm}

\Needspace{7\baselineskip}
\section{Experiments and results}
\label{sec:experiments}

\subsection{\revision{Experimental setup}}

\revision{\textbf{Datasets and metrics.} We evaluate the same three-stage method on three public imaging tasks. \textbf{REFUGE2} contributes 400 test fundus images, comprising 80 glaucoma and 320 non-glaucoma cases \cite{fang2022refuge2,orlando2020refuge}. The primary metric is glaucoma F1. \textbf{BUSI} contributes all 780 ultrasound images: 133 normal, 437 benign, and 210 malignant \cite{aldhabyani2020busi}. We use three-class macro-F1.} For \textbf{HAM10000}, we follow the 642-image benchmark cohort released by~DermAgent~\cite{liu2026dermagent}, excluding three near duplicates of DermFM-Zero-Open pretraining images to prevent data leakage, yielding 639 evaluation cases. The cohort contains 49 actinic keratoses or intraepithelial carcinomas, 49 basal cell carcinomas (BCC), 53 benign keratosis-like lesions, 50 dermatofibromas, 58 melanomas, 330 melanocytic nevi, and 50 vascular lesions \cite{tschandl2018ham}. Its primary metric is seven-class accuracy.

\textbf{Baselines.} Table~\ref{tab:baselines} compares three ways of interpreting the same images. Qwen3.8-27B~\cite{qwen2026qwen38} and MiMo-v2.6-Flash~\cite{xiaomi2026mimo} provide direct image predictions. We use MiMo-v2.6-Flash for both agent adaptations to compare tool-guided assessment in MedAgent-Pro~\cite{wang2026medagentpro} with specialist consultation in MDTeamGPT~\cite{chen2026mdteamgpt}. JustRAIGS~\cite{madadi2026justraigs}, BUS-CBM~\cite{bunnell2024buscbm}, and DermFM-Zero-Open~\cite{dermfmsoftware} measure what a task-specific model achieves alone. All comparisons use the same images, label sets, and metrics within each task.

\textbf{Evaluation protocol.} We held BASE fixed and paired each InHoC run with its subsequent PostHoC review. We report the mean and sample standard deviation (SD) across three runs. To estimate paired 95\% confidence intervals (CIs) for differences between stages, we jointly resampled case groups and run indices in 20,000 bootstrap draws, preserving stage pairings. We grouped images by image hash for REFUGE2 and BUSI and by lesion for HAM10000.

\textbf{Implementation details.} We sampled $K=3$ CAs at temperature 0.7 for each of $S=3$ sources: direct image reading, structured evidence, and specialist prediction. Both reviews used MiMo-v2.6-Flash at temperature zero. We paired RetSAM~\cite{retsamsoftware} with JustRAIGS~\cite{madadi2026justraigs} for REFUGE2, MedSAM2~\cite{medsam2software} with BUS-CBM~\cite{bunnell2024buscbm} for BUSI, and MAKE~\cite{yan2025make} with DermFM-Zero-Open~\cite{dermfmsoftware} for HAM10000. Each HAM10000 case used a single image throughout.

\subsection{\revision{Main results}}

\revision{Both reviews improve the task score in every run (Table~\ref{tab:main-results}). The larger gain on REFUGE2 comes from InHoC, which adds 7.641 percentage points (pp) in glaucoma F1. PostHoC adds another 1.861 pp. On BUSI and HAM10000, PostHoC provides the larger gain, adding 2.906 pp in macro-F1 and 7.720 pp in accuracy. Paired intervals for the stage gains are reported in~\ref{app:paired-results}.}

\begin{table*}[t]
\centering
\caption{\revision{Diagnostic performance on REFUGE2 ($N=400$), BUSI ($N=780$), and HAM10000 ($N=639$). InHoC and PostHoC show the mean and sample SD of three paired runs from fixed BASE evidence. Parentheses give the gain over the preceding stage in percentage points (pp). Bold identifies the highest mean or single score per task.}}
\label{tab:baselines}
\label{tab:main-results}
\normalsize
\setlength{\tabcolsep}{4pt}
\renewcommand{\arraystretch}{1.12}
\sbox{\manuscripttablebox}{%
\begin{tabular*}{\textwidth}{@{\extracolsep{\fill}}llrrr@{}}
\toprule
System & Backbone & \shortstack{REFUGE2\\Glaucoma F1} & \shortstack{BUSI\\Macro-F1} & \shortstack{HAM10000\\Accuracy} \\
\midrule
\multicolumn{5}{@{}l}{\textit{General-purpose multimodal models}} \\[-1pt]
Qwen3.8-27B~\cite{qwen2026qwen38} & Native VLM & 0.328 & 0.424 & 0.554 \\
MiMo-v2.6-Flash~\cite{xiaomi2026mimo} & Native VLM & 0.373 & 0.558 & 0.421 \\
\midrule
\multicolumn{5}{@{}l}{\textit{General agent systems}} \\[-1pt]
MedAgent-Pro adaptation~\cite{wang2026medagentpro} & MiMo-v2.6-Flash & 0.418 & 0.509 & 0.560 \\
MDTeamGPT adaptation~\cite{chen2026mdteamgpt} & MiMo-v2.6-Flash & 0.390 & 0.718 & 0.523 \\
\midrule
\multicolumn{5}{@{}l}{\textit{Task-specific models}} \\[-1pt]
JustRAIGS ensemble~\cite{madadi2026justraigs} & Native ensemble & 0.650 & \textemdash & \textemdash \\
BUS-CBM adaptation~\cite{bunnell2024buscbm} & ResNet-101 & \textemdash & 0.500 & \textemdash \\
DermFM-Zero-Open~\cite{dermfmsoftware} & Native VLM & \textemdash & \textemdash & 0.786 \\
\midrule
\multicolumn{5}{@{}l}{\textit{Dual-Stage Expert Review (DSER)}} \\[-1pt]
BASE & MiMo-v2.6-Flash & 0.622 & 0.708 & 0.667 \\
\addlinespace[3pt]
BASE + InHoC & MiMo-v2.6-Flash & \shortstack[r]{$0.699\pm0.000$\\\revision{\scriptsize (+7.641)}} & \shortstack[r]{$0.732\pm0.005$\\\revision{\scriptsize (+2.358)}} & \shortstack[r]{$0.731\pm0.005$\\\revision{\scriptsize (+6.468)}} \\
\addlinespace[3pt]
BASE + InHoC + PostHoC & MiMo-v2.6-Flash & \shortstack[r]{$\mathbf{0.717}\pm0.000$\\\revision{\scriptsize (+1.861)}} & \shortstack[r]{$\mathbf{0.761}\pm0.005$\\\revision{\scriptsize (+2.906)}} & \shortstack[r]{$\mathbf{0.809}\pm0.004$\\\revision{\scriptsize (+7.720)}} \\
\bottomrule
\end{tabular*}}
\typeout{TABLE-LAYOUT baselines: natural=\the\wd\manuscripttablebox; available=\the\textwidth}
\ifdim\wd\manuscripttablebox>\textwidth
\resizebox{\textwidth}{!}{\usebox{\manuscripttablebox}}
\else\usebox{\manuscripttablebox}\fi
\end{table*}

\revision{The strongest external comparator differs by task. JustRAIGS scores 0.650 on REFUGE2, the MDTeamGPT adaptation reaches 0.718 on BUSI, and DermFM-Zero-Open achieves 0.786 on HAM10000. The complete DSER pipeline exceeds all three comparators. We also compare DSER with the strongest individual evidence source and the native specialist on each task (\ref{app:paired-results}, Table~\ref{tab:sources}). The corresponding gains are 5.057, 7.630, and 2.295 pp.}

\revision{On HAM10000, PostHoC reaches 0.812, 0.804 and 0.809 across the three runs, compared with 0.786 for single-view DermFM. The mean gain is 2.295 pp (paired 95\% CI, 0.723 to 3.958 pp). Final predictions agree across all runs for 622 of 639 HAM10000 images, 400 of 400 REFUGE2 images, and 737 of 780 BUSI images (Table~\ref{tab:stability}).}

\begin{figure}[t]
\centering
\includegraphics[width=\columnwidth]{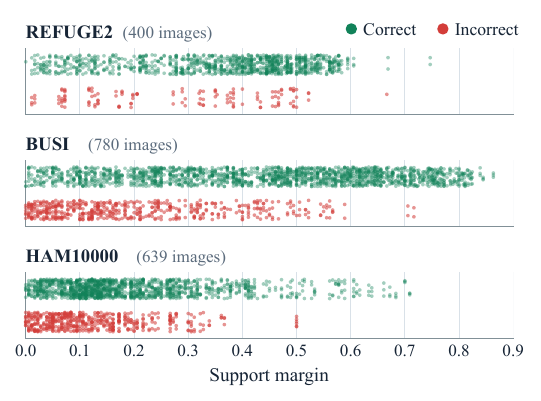}
\caption{\revision{Support margin and correctness before PostHoC. Each dot represents one image in one of three runs. Green marks a correct InHoC decision and red an incorrect one. Horizontal position is the gap between the two highest fused support scores after InHoC. Smaller margins are associated with higher error rates.}}
\label{fig:uncertainty-margin}
\end{figure}

\Needspace{6\baselineskip}
\subsection{Error rates by support margin}

We compared the lowest and highest quarters of the InHoC margins across three runs, retaining ties at both cutoffs (Fig.~\ref{fig:uncertainty-margin}). Error rates were higher in the low-margin group on REFUGE2 (18.8\% vs.\ 6.2\%), BUSI (48.5\% vs.\ 1.0\%), and HAM10000 (44.4\% vs.\ 13.0\%). PostHoC reviews a case whenever a feasible path can change the winner.

\subsection{Prediction transitions}

\begin{table}[t]
\centering
\caption{\revision{Changes in correctness by stage. Each InHoC or PostHoC entry gives wrong-to-right/right-to-wrong counts relative to the preceding stage. W and R denote wrong and right decisions. WWR identifies BASE errors first corrected by PostHoC. Net is the change in the number correct from BASE to PostHoC.}}
\label{tab:transitions}
\small
\setlength{\tabcolsep}{2pt}
\renewcommand{\arraystretch}{1.13}
\begin{tabular*}{\linewidth}{@{\extracolsep{\fill}}lrrrrr@{}}
\toprule
Task & Run & InHoC & PostHoC & WWR & Net \\
\midrule
REFUGE2 & 0 & 10/3 & 3/0 & 3 & $+10$ \\
 & 1 & 10/3 & 3/0 & 3 & $+10$ \\
 & 2 & 10/3 & 3/0 & 3 & $+10$ \\
\addlinespace
BUSI & 0 & 28/13 & 33/22 & 26 & $+26$ \\
 & 1 & 22/12 & 32/24 & 28 & $+18$ \\
 & 2 & 26/15 & 34/21 & 26 & $+24$ \\
\addlinespace
HAM10000 & 0 & 53/10 & 57/7 & 51 & $+93$ \\
 & 1 & 53/15 & 59/9 & 50 & $+88$ \\
 & 2 & 53/10 & 54/6 & 49 & $+91$ \\
\addlinespace
\bottomrule
\end{tabular*}
\end{table}

\revision{On REFUGE2, InHoC yields 7 net corrections per run and PostHoC adds 3 (Table~\ref{tab:transitions}). PostHoC yields 8--13 net corrections per run on BUSI and 48--50 on HAM10000.}

\ref{app:cases} traces six corrections from the original readings to the final decision.

\subsection{\revision{Error rates by routing status}}

\begin{table}[t]
\centering
\caption{\revision{InHoC error rates by PostHoC routing status. A case enters review if a feasible source revision can change the diagnosis. Each group pools image--run pairs across three runs.}}
\label{tab:routing}
\small
\setlength{\tabcolsep}{2pt}
\renewcommand{\arraystretch}{1.13}
\begin{tabular*}{\linewidth}{@{\extracolsep{\fill}}lrrrr@{}}
\toprule
& \multicolumn{2}{c}{Routed} & \multicolumn{2}{c}{Not routed} \\
\cmidrule(lr){2-3}\cmidrule(l){4-5}
Task & Errors/total & Rate & Errors/total & Rate \\
\midrule
REFUGE2 & 73/563 & 12.966\% & 59/637 & 9.262\% \\
BUSI & 419/1112 & 37.680\% & 112/1228 & 9.121\% \\
HAM10000 & 467/1530 & 30.523\% & 48/387 & 12.403\% \\
\bottomrule
\end{tabular*}
\end{table}

In every run on all three tasks, images routed to PostHoC had a higher InHoC error rate than those left unrouted (\mbox{Table~\ref{tab:routing}}). Across runs, the error rate in the routed group was 4.1 times as high on BUSI and 2.5 times as high on HAM10000.

\revision{Of the 278 errors corrected by PostHoC across runs, 231 required changes to one source, 42 to two sources and five to all three. Each correction counts one image in one run.}

\subsection{Ablation of the two review stages}

\begin{table}[t]
\centering
\caption{\revision{Ablations of InHoC source adjudication, PostHoC revision actions, and the upstream state supplied to PostHoC. Values are three-run means under the same fixed BASE evidence. Bold marks the complete method in each panel.}}
\label{tab:review-components}
\small
\setlength{\tabcolsep}{2pt}
\renewcommand{\arraystretch}{1.05}
\begin{tabular*}{\linewidth}{@{\extracolsep{\fill}}lrrr@{}}
\toprule
Method & REFUGE2 & BUSI & HAM10000 \\
\midrule
\multicolumn{4}{@{}l}{\textbf{(a) InHoC source adjudication}} \\
CA voting & 0.586 & 0.703 & 0.582 \\
Source abstention & 0.628 & 0.697 & 0.717 \\
CA-only adjudication & 0.676 & 0.726 & 0.732 \\
Independent rereading & 0.661 & 0.722 & 0.711 \\
Full InHoC & \textbf{0.699} & \textbf{0.732} & \textbf{0.731} \\
\midrule
\multicolumn{4}{@{}l}{\textbf{(b) PostHoC revision actions}} \\
Direct reassessment & 0.712 & 0.741 & 0.795 \\
Restoration only & 0.699 & 0.746 & 0.772 \\
Withdrawal only & 0.712 & 0.760 & 0.802 \\
Full PostHoC & \textbf{0.717} & \textbf{0.761} & \textbf{0.809} \\
\midrule
\multicolumn{4}{@{}l}{\textbf{(c) InHoC input to PostHoC}} \\
BASE + PostHoC & 0.676 & 0.729 & 0.798 \\
Source abstention + PostHoC & 0.672 & 0.746 & 0.802 \\
CA-only + PostHoC & 0.703 & 0.747 & 0.806 \\
Rereading + PostHoC & 0.696 & 0.756 & 0.804 \\
Full DSER & \textbf{0.717} & \textbf{0.761} & \textbf{0.809} \\
\bottomrule
\end{tabular*}
\end{table}

\revision{\textbf{InHoC.} The CA-only and independent rereading controls give the reviewer the three CAs alone or the source observation alone, respectively. Both retain the same native classification rule. Full InHoC outperformed CA voting on all three tasks (Table~\ref{tab:review-components}a). Relative to source abstention, adjudication raised the mean score by 7.089 pp on REFUGE2, 3.479 pp on BUSI, and 1.461 pp on HAM10000. Full InHoC scored highest on REFUGE2 and BUSI. On HAM10000, CA-only adjudication scored slightly higher before PostHoC.}

\revision{\textbf{PostHoC.} With InHoC fixed, the complete PostHoC revision set outperformed direct reassessment, restoration alone and withdrawal alone on all three tasks (Table~\ref{tab:review-components}b). The largest separation appears on HAM10000, where the complete action set reaches 0.809 compared with 0.772 for restoration alone and 0.802 for withdrawal alone.}

\Needspace{7\baselineskip}
\revision{\textbf{Effect on the final diagnosis.} Inserting InHoC between BASE and PostHoC improved the final score on every task (\mbox{Table~\ref{tab:review-components}c}). Relative to applying PostHoC directly to BASE, the full pipeline increases the mean score by 4.077 pp on REFUGE2, 3.219 pp on BUSI, and 1.095 pp on HAM10000. The complete DSER path is also the highest-scoring upstream condition on all three tasks.}

\section{Discussion}
\label{sec:discussion}

\subsection{Complementary levels of evidence adjudication}

\revision{InHoC and PostHoC address different consequences of conflicting evidence. InHoC checks a source's interpretation independently of the fused diagnosis. PostHoC assesses whether changing one or more source interpretations can support a competing diagnosis. The correction trajectories show contributions from both stages, with some images reaching the same correct diagnosis through different stages across runs. Stable final predictions can thus coexist with variation in the review process.}

\subsection{Margin-guided counterfactual evidence revision}

The effect of a source revision depends on its contribution relative to the other sources. In the BUSI case in \ref{app:cases}, restoring a reading that assigned equal support to benign and malignant findings removed a strong benign preference. The remaining evidence then favored malignancy. A historical reading can therefore change the diagnosis without itself favoring the alternative. Searching recorded revisions makes this relationship explicit and identifies how many sources must change.

\revision{InHoC can change which revisions are possible even when the leading diagnosis stays the same. On BUSI, the updated source scores alter the executable revision paths while preserving the fused winner on many cases. PostHoC can then use a revised image or instrument account to cross the remaining decision boundary. In one such scan, malignancy still led after InHoC, but the revised image reading gave enough support to normal tissue for withdrawal of the specialist preference to make normal the winner.}

\subsection{Task-specific correction patterns}

On REFUGE2, InHoC accounted for seven of the ten net corrections in each run. On BUSI, PostHoC corrected 32--34 errors and introduced 21--24 new errors per run (Table~\ref{tab:transitions}). On HAM10000, PostHoC improved accuracy by 7.720 pp over InHoC and 2.295 pp over DermFM alone. The dermoscopy cases in \ref{app:cases} illustrate how the agent can recover a specialist's correct reading or overturn an incorrect one.

\Needspace{12\baselineskip}
\section{Conclusion}
\label{sec:conclusion}

\revision{DSER keeps alternative readings available after fusion. InHoC resolves disagreements within a source, and PostHoC tests which recorded changes could reverse the diagnosis. Both stages improved scores in all nine paired evaluations. Revising a single source accounted for 231 of 278 PostHoC corrections across runs. Each revision identifies the interpretation that changed the diagnosis and quantifies its contribution to the decision.}

\section*{CRediT authorship contribution statement}
\textbf{Tinghan Xu:} Methodology, Software, Investigation, Formal analysis, Writing -- original draft.
\textbf{Feng Liang:} Conceptualization, Investigation, Writing -- review \& editing.
\textbf{Naifu Jiang:} Formal analysis.
\textbf{Peikai Chen:} Formal analysis.
\textbf{Michael KT To:} Conceptualization, Resources.
\textbf{Yong Hu:} Conceptualization, Funding acquisition.

\section*{Funding}
{\raggedright
\revision{This work was supported by the Shenzhen Clinical Research Center for Rare Diseases (LCYSSQ20220823091402005), the Sanming Project of Medicine in Shenzhen (No. SZSM202311022), and Guangdong Province Key Projects in Artificial Intelligence (Intelligent Robots) (No. 2025ZDZX3047).} The funders had no role in study design, data collection, analysis or interpretation, manuscript preparation, or the decision to submit for publication.\par}

\section*{Data availability}
The images and reference labels are available from the original providers of REFUGE2~\cite{fang2022refuge2}, BUSI~\cite{aldhabyani2020busi}, and HAM10000~\cite{tschandl2018ham} under their respective terms. We used the HAM10000 subset defined by DermAgent~\cite{liu2026dermagent} with the three exclusions described in Section~\ref{sec:experiments}. The derived predictions and analysis code have not been deposited in a public repository.

\section*{Declaration of competing interest}
The authors declare no competing interests.

\section*{Declaration of generative AI and AI-assisted technologies in the manuscript preparation process}
During preparation of this manuscript, ChatGPT was used to assist with language editing and polishing. The authors reviewed and edited the text and take responsibility for the final manuscript.

\bibliographystyle{elsarticle-num-compact}
\setlength{\bibsep}{0pt}
{\renewcommand{\bibfont}{\fontsize{8}{9}\selectfont}\bibliography{references}}

\clearpage
\appendix
\setcounter{figure}{0}
\setcounter{table}{0}
\onecolumn
\setlength{\intextsep}{8pt plus 2pt minus 2pt}
\renewcommand{\thetable}{\Alph{section}.\arabic{table}}
\section{Case studies}
\label{app:cases}
\definecolor{caseblue}{HTML}{205B98}
\definecolor{casegreen}{HTML}{176B43}
\definecolor{casered}{HTML}{A33B3B}
\newcommand{\caseupdate}[1]{\textcolor{casegreen}{\textbf{#1}}}
\newcommand{\caseold}[1]{\textcolor{casered}{#1}}
\newcommand{\caseheading}[1]{\par\medskip\noindent
  \begingroup\setlength{\fboxsep}{4pt}\colorbox{caseblue!8}{%
  \parbox{\dimexpr\linewidth-2\fboxsep\relax}{\color{caseblue}\textbf{#1}}}\endgroup\par\medskip}
\newsavebox{\casepagebox}
\newenvironment{casepage}{%
  \clearpage\begin{lrbox}{\casepagebox}\begin{minipage}{\linewidth}%
  \fontsize{8.5}{9.7}\selectfont\raggedright
  \setlength{\parindent}{0pt}\setlength{\parskip}{2pt}%
  \setlength{\tabcolsep}{2.5pt}\renewcommand{\arraystretch}{1.0}%
  \setlength{\columnsep}{12pt}\setlength{\multicolsep}{2pt}%
}{%
  \end{minipage}\end{lrbox}%
  \typeout{CASE-PAGE height=\the\dimexpr\ht\casepagebox+\dp\casepagebox\relax; available=\the\textheight}%
  \ifdim\dimexpr\ht\casepagebox+\dp\casepagebox\relax>\textheight
    \PackageWarning{case-layout}{Case study exceeds one page}%
  \fi
  \noindent\usebox{\casepagebox}\par\clearpage
}
\newcommand{\casestep}[1]{\par\Needspace{6\baselineskip}\addvspace{5pt}\noindent\textbf{#1}\par\nobreak}
\revision{The six cases follow an image from its original evidence through both expert reviews. Each task includes an InHoC correction and a PostHoC correction. We give the three source assessments, the conflicting CA readings, the recorded expert findings, the executed evidence update, and the result in each repetition.}

\revision{A trajectory records correctness in \textbf{BASE $\rightarrow$ InHoC $\rightarrow$ PostHoC} order. \textbf{W} means a wrong diagnosis and \textbf{R} a right diagnosis relative to the reference label. Thus \textbf{WRR means wrong $\rightarrow$ right $\rightarrow$ right}, and \textbf{WWR means wrong $\rightarrow$ wrong $\rightarrow$ right}. Both patterns recur in all three runs of the selected cases.}

Each support pair lists the initial incorrect diagnosis first and the reference diagnosis second. The two scores need not sum to one. Confidence describes certainty in a CA interpretation. A plus sign between leaders denotes a tie. Each update replaces a complete source vector. We trace run 0 in detail and compare all three runs.

\revision{HAM10000 labels are abbreviated as BKL for benign keratosis-like lesions, NV for melanocytic nevi, DF for dermatofibroma, MEL for melanoma, AKIEC for actinic keratoses or intraepithelial carcinomas, BCC for basal cell carcinoma, and VASC for vascular lesions.}
\subsection{Image-level stability}
\revision{Table~\ref{tab:stability} separates agreement on a label from agreement on correctness. On HAM10000, PostHoC classified 510 images correctly and 117 incorrectly in all three runs. Of the 17 images whose labels varied, 12 changed correctness and five received different incorrect labels.}
\begin{table}[H]
\centering
\caption{Prediction stability over three runs. The last three columns partition the images by correctness.}
\label{tab:stability}
\small
\begin{tabular*}{\linewidth}{@{\extracolsep{\fill}}lrrrrr@{}}
\toprule
Task & Stage & Same label & Always correct & Always wrong & Mixed \\
\midrule
REFUGE2 & InHoC & 400/400 & 356 & 44 & 0 \\
 & PostHoC & 400/400 & 359 & 41 & 0 \\
\addlinespace
BUSI & InHoC & 731/780 & 579 & 156 & 45 \\
 & PostHoC & 737/780 & 594 & 147 & 39 \\
\addlinespace
HAM10000 & InHoC & 634/639 & 464 & 170 & 5 \\
 & PostHoC & 622/639 & 510 & 117 & 12 \\
\addlinespace
\bottomrule
\end{tabular*}
\end{table}

\subsection{Which corrections recur across runs?}
\revision{Table~\ref{tab:trajectories} gives the BASE--InHoC--PostHoC distribution for every run. The following cases illustrate the two correction trajectories that end in a correct diagnosis after an initial error.}
\begin{table}[H]
\centering
\caption{All correctness trajectories in BASE--InHoC--PostHoC order. R denotes correct and W incorrect. Each row sums to the task cohort size.}
\label{tab:trajectories}
\small
\setlength{\tabcolsep}{1.7pt}
\renewcommand{\arraystretch}{1.0}
\begin{tabular*}{\linewidth}{@{\extracolsep{\fill}}llrrrrrrrr@{}}
\toprule
Task & Run & RRR & RRW & RWR & RWW & WRR & WRW & WWR & WWW \\
\midrule
REFUGE2 & 0 & 346 & 0 & 0 & 3 & 10 & 0 & 3 & 38 \\
 & 1 & 346 & 0 & 0 & 3 & 10 & 0 & 3 & 38 \\
 & 2 & 346 & 0 & 0 & 3 & 10 & 0 & 3 & 38 \\
\addlinespace
BUSI & 0 & 563 & 15 & 7 & 6 & 21 & 7 & 26 & 135 \\
 & 1 & 563 & 16 & 4 & 8 & 14 & 8 & 28 & 139 \\
 & 2 & 562 & 14 & 8 & 7 & 19 & 7 & 26 & 137 \\
\addlinespace
HAM10000 & 0 & 412 & 4 & 6 & 4 & 50 & 3 & 51 & 109 \\
 & 1 & 404 & 7 & 9 & 6 & 51 & 2 & 50 & 110 \\
 & 2 & 411 & 5 & 5 & 5 & 52 & 1 & 49 & 111 \\
\addlinespace
\bottomrule
\end{tabular*}
\end{table}

\begin{casepage}
\subsection{REFUGE2}
\caseheading{Reassessing cupping changes the fused diagnosis}
\noindent\begin{minipage}[c]{.21\linewidth}\centering
\includegraphics[width=\linewidth,height=27mm,keepaspectratio]{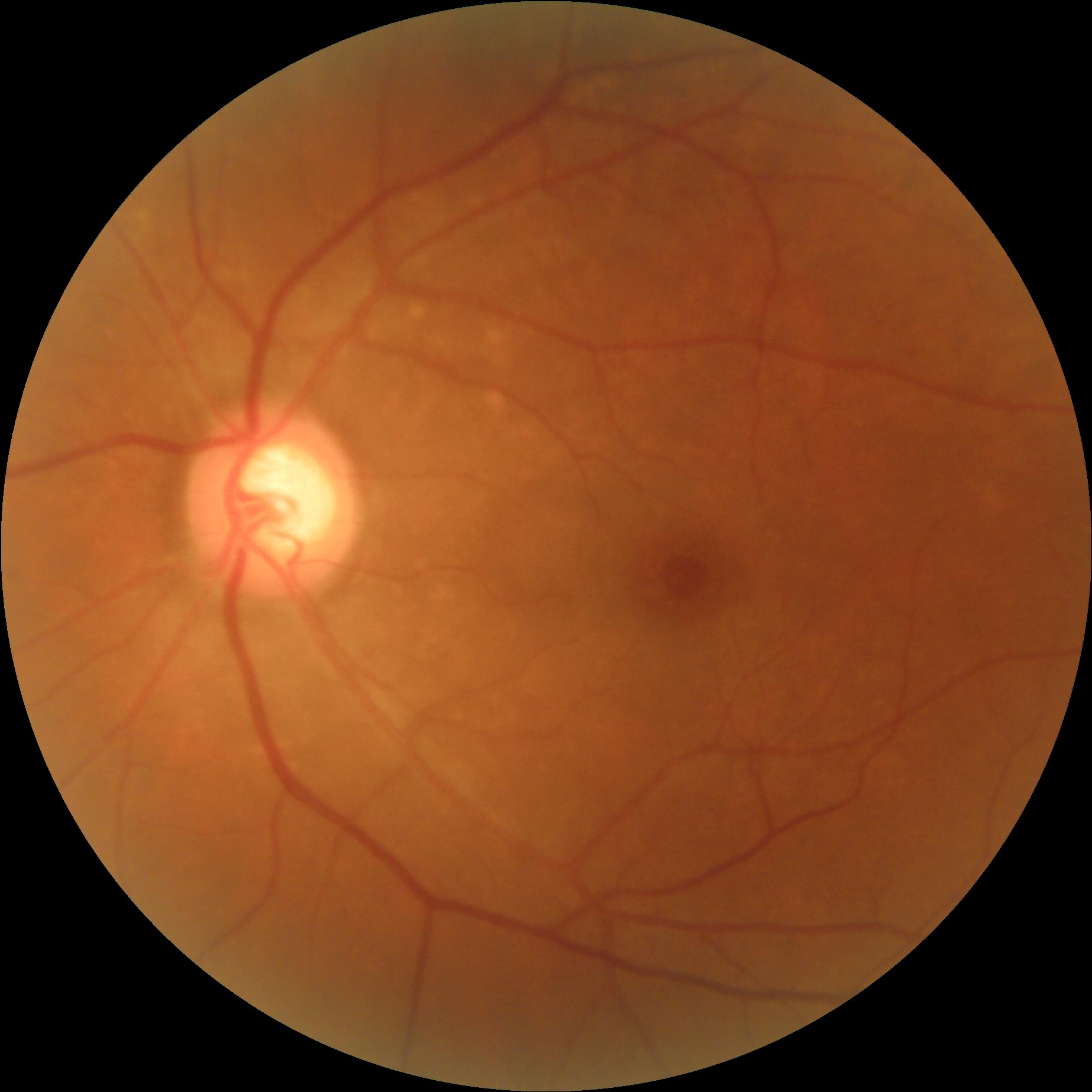}
\end{minipage}\hfill\begin{minipage}[c]{.76\linewidth}
\textbf{Case T0017.} Reference diagnosis glaucoma.\par\smallskip
\textbf{Trajectory} \quad WRR \quad (wrong, right, right).\par\smallskip
The reference diagnosis is glaucoma. The image readings favor glaucoma, but their moderate support is outweighed by the structured and specialist sources. InHoC reviews the disagreement about the optic cup and rim, strengthens the shared image-source preference, and changes the final diagnosis.
\end{minipage}\par\medskip
\begin{multicols}{2}
\casestep{1. BASE evidence and fusion}
The direct source assigns 0.633 to glaucoma and 0.367 to non-glaucoma. The other sources favor non-glaucoma. The structured record describes a cup-to-disc ratio of 0.570, cup area fraction of approximately 0.350, and rim widths of 22, 25, 27, and 13 pixels in the superior, inferior, nasal, and temporal regions. Its CAs read these measurements as relatively preserved geometry. The specialist record gives a JustRAIGS referral score of approximately 0.133 without flagged signs. Equal-source fusion therefore selects non-glaucoma, despite the positive image readings.
\par
\noindent\textbf{Support order throughout this case} \quad \caseold{non-glaucoma} / \caseupdate{glaucoma}.
\par\smallskip
\noindent\begin{tabularx}{\linewidth}{@{}lXXX@{}}\toprule
Source & BASE & InHoC & PostHoC \\
\midrule
Direct image & 0.367 / 0.633 & 0.100 / 0.900 & 0.100 / 0.900 \\
Structured & 0.567 / 0.467 & 0.567 / 0.467 & 0.567 / 0.467 \\
Specialist & 0.767 / 0.200 & 0.767 / 0.200 & 0.767 / 0.200 \\
\bottomrule\end{tabularx}\par\medskip
\casestep{2. The three conflicting CA readings}
All three image CAs notice the large, pale central cup. CA 1 and CA 3 rank glaucoma first. CA 2 ties the two diagnoses because the rim is still visible and focal damage is unresolved. Their leading sets differ, so this source triggers InHoC even though glaucoma belongs to every leading set.
\par
\noindent\textbf{CA 1} \quad support 0.300 / 0.700, confidence 0.500 / 0.600.\par
\textit{non-glaucoma.} The neuroretinal rim appears relatively preserved without obvious notching, hemorrhages, or retinal nerve fiber layer defects, but the image quality and lack of comparison limit exclusion of glaucoma.\par
\textit{glaucoma.} The optic disc shows a prominent, centrally pale cup occupying a substantial portion of the disc area (suggesting an elevated cup-to-disc ratio), which is a characteristic structural sign of glaucomatous optic neuropathy.\par\smallskip
\noindent\textbf{CA 2} \quad support 0.500 / 0.500, confidence 0.600 / 0.600.\par
\textit{non-glaucoma.} No clear focal rim notching, disc hemorrhages, or retinal nerve fiber layer defects are visible, and vessels appear to cross the disc margin without bayoneting, but the large central cup prevents confidently excluding early glaucoma.\par
\textit{glaucoma.} The optic disc shows a notably large, bright central cup with a high cup-to-disc ratio, suggesting possible glaucomatous cupping, but the neuroretinal rim appears relatively preserved and image quality limits definitive assessment of rim thinning or nerve fiber layer loss.\par\smallskip
\noindent\textbf{CA 3} \quad support 0.300 / 0.700, confidence 0.600 / 0.600.\par
\textit{non-glaucoma.} The enlarged cup could reflect physiologic cupping or image quality limits. No definitive focal notching or nerve fiber layer defects are clearly visible, but the apparent cupping still weighs against a fully normal disc.\par
\textit{glaucoma.} The optic disc shows a prominent, pale central cup occupying a large fraction of the disc, suggesting an increased cup-to-disc ratio with neuroretinal rim thinning, consistent with glaucomatous optic neuropathy.\par\smallskip
\noindent\textbf{Full-vector CA leaders} \quad glaucoma, glaucoma + non-glaucoma, glaucoma.
\par
\casestep{3. InHoC finding and adjudication}
\noindent\textit{Recorded source-review finding.} The optic disc at left-center shows a bright central cup occupying a large fraction of the disc with an apparently enlarged cup-to-disc ratio, but the image is somewhat hazy and no definite focal rim notching, disc hemorrhage, or RNFL defect is resolved, so the observed cupping is compatible with both glaucomatous and physiologic explanations.\par\smallskip
The review assigns 0.600 to glaucoma and 0.500 to non-glaucoma. The cup occupies much of the disc, although haze limits the assessment of focal damage. Glaucoma is the only leader shared by all three CAs and the unique leader of the review. Equation~\eqref{eq:canonical} therefore assigns it 0.900 and non-glaucoma 0.100. The two unchanged sources still favor non-glaucoma, but the revised image reading reverses the fused decision.
\par
\casestep{4. PostHoC evidence review}
The low referral score alone does not activate a negative model review. The negative rule also requires glaucoma support below 0.900 in every active source. The reviewed direct source reaches 0.900, so this condition fails. The saved decision is to retain under ambiguity. No additional PostHoC reader response is recorded for this case, and all source vectors and the glaucoma winner are retained.
\par
\casestep{5. Executed update and result}
PostHoC retains the InHoC winner and all three active source vectors. This example traces an InHoC correction to a source-level change. The expert checks the disputed cup appearance, the canonical rule strengthens a confirmed common leader, and re-fusion overcomes two sources that favor the wrong class.
\par\medskip
\noindent\begin{tabularx}{\linewidth}{@{}lXXX@{}}\toprule
Run & BASE & InHoC & PostHoC \\
\midrule
0 & \caseold{non-glaucoma}\par 0.567 / 0.433 & \caseupdate{glaucoma}\par 0.478 / 0.522 & \caseupdate{glaucoma}\par 0.478 / 0.522 \\
1 & \caseold{non-glaucoma}\par 0.567 / 0.433 & \caseupdate{glaucoma}\par 0.478 / 0.522 & \caseupdate{glaucoma}\par 0.478 / 0.522 \\
2 & \caseold{non-glaucoma}\par 0.567 / 0.433 & \caseupdate{glaucoma}\par 0.478 / 0.522 & \caseupdate{glaucoma}\par 0.478 / 0.522 \\
\bottomrule\end{tabularx}\par\medskip
\noindent\textbf{Across repetitions.} All three runs produce the same fused supports and the same WRR trajectory. Each retains glaucoma at PostHoC without a further source update.
\par\end{multicols}
\end{casepage}
\begin{casepage}
\caseheading{An inferior rim finding prompts withdrawal of a conflicting interpretation}
\noindent\begin{minipage}[c]{.21\linewidth}\centering
\includegraphics[width=\linewidth,height=27mm,keepaspectratio]{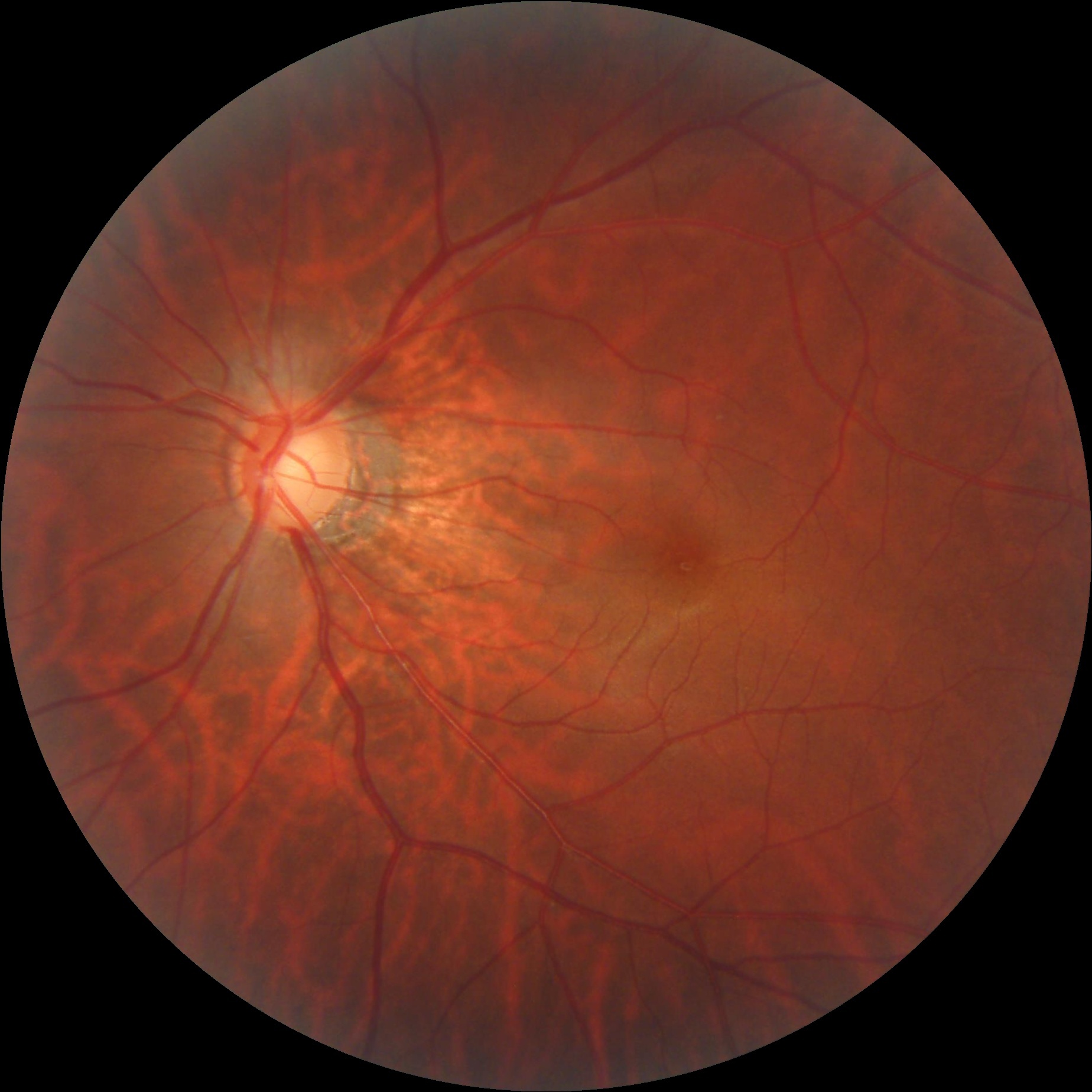}
\end{minipage}\hfill\begin{minipage}[c]{.76\linewidth}
\textbf{Case T0021.} Reference diagnosis glaucoma.\par\smallskip
\textbf{Trajectory} \quad WWR \quad (wrong, wrong, right).\par\smallskip
The image alone leaves glaucoma unresolved. A specialist finding at the inferior rim warrants a second look at the structural preference for non-glaucoma. Removing that preference is sufficient to reverse the decision.
\end{minipage}\par\medskip
\begin{multicols}{2}
\casestep{1. BASE evidence and fusion}
The image and structural sources favor non-glaucoma. The latter contributes the larger difference, 0.650 against 0.317. The specialist readings favor glaucoma by 0.150. Averaging the three sources leaves glaucoma behind even though the referral model flags an abnormal inferior rim.
\par
\noindent\textbf{Support order throughout this case} \quad \caseold{non-glaucoma} / \caseupdate{glaucoma}.
\par\smallskip
\noindent\begin{tabularx}{\linewidth}{@{}lXXX@{}}\toprule
Source & BASE & InHoC & PostHoC \\
\midrule
Direct image & 0.567 / 0.433 & 0.500 / 0.500 & 0.500 / 0.500 \\
Structured & 0.650 / 0.317 & 0.650 / 0.317 & 0.483 / 0.483 \\
Specialist & 0.517 / 0.667 & 0.517 / 0.667 & 0.517 / 0.667 \\
\bottomrule\end{tabularx}\par\medskip
\casestep{2. The three conflicting CA readings}
The image readers differ on how much the visible rim can exclude glaucomatous damage. CA 1 gives the two diagnoses equal support. CA 2 and CA 3 favor non-glaucoma. The source therefore enters review without a majority favoring glaucoma.
\par
\noindent\textbf{CA 1} \quad support 0.500 / 0.500, confidence 0.600 / 0.600.\par
\textit{non-glaucoma.} No definite glaucomatous features such as marked cupping, rim thinning, or peripapillary atrophy are clearly visible, but poor image quality limits confidence in excluding pathology.\par
\textit{glaucoma.} The optic disc appears to have a relatively large central cup, but the image is hazy, preventing reliable assessment of cup-to-disc ratio, neuroretinal rim thinning, or disc hemorrhages. Findings are inconclusive.\par\smallskip
\noindent\textbf{CA 2} \quad support 0.600 / 0.400, confidence 0.400 / 0.400.\par
\textit{non-glaucoma.} No definitive glaucomatous damage is visible: the neuroretinal rim appears intact, vessels show no bayoneting or nasal displacement, and there are no disc hemorrhages or retinal nerve fiber layer defects.\par
\textit{glaucoma.} The optic disc shows a relatively large, pale central cup suggesting a high cup-to-disc ratio, but the neuroretinal rim thickness and color appear preserved without obvious notching or nerve fiber layer defects. Findings are equivocal for glaucoma.\par\smallskip
\noindent\textbf{CA 3} \quad support 0.600 / 0.400, confidence 0.500 / 0.500.\par
\textit{non-glaucoma.} No definitive glaucomatous changes (such as marked cupping, disc hemorrhages, or nerve fiber layer defects) are clearly visible. However, the image is somewhat hazy, so absence of findings is not conclusive evidence.\par
\textit{glaucoma.} The optic disc appears bright with a prominent central cup, but the cup-to-disc ratio is not clearly enlarged and neuroretinal rim thickness cannot be precisely measured. Image quality limits assessment of glaucomatous features.\par\smallskip
\noindent\textbf{Full-vector CA leaders} \quad glaucoma + non-glaucoma, non-glaucoma, non-glaucoma.
\par
\casestep{3. InHoC finding and adjudication}
\noindent\textit{Recorded source-review finding.} The optic disc (left of center) shows a bright central cup with a visible neuroretinal rim that appears preserved in thickness. No definite disc hemorrhage, marked cupping, or nerve-fiber-layer defect is resolved in this hazy image, so the source does not discriminate between glaucoma and non-glaucoma.\par\smallskip
The reviewer sees a bright cup bounded by a visible rim, but the haze limits inspection of small defects. Equal supports remove the initial image preference for non-glaucoma. The structural source still outweighs the specialist, leaving glaucoma behind by 0.061.
\par
\casestep{4. PostHoC evidence review}
JustRAIGS gives a referral score of 0.851 and flags inferior neuroretinal rim appearance. Together these satisfy the positive referral rule. The system proposes glaucoma and searches the recorded options for the smallest change that would make it the unique winner.
\par
\casestep{5. Executed update and result}
PostHoC withdraws the diagnostic preference of the structured source. The displayed source supports move from 0.650 / 0.317 to 0.483 / 0.483. The reference diagnosis moves from a deficit of 0.061 to an advantage of 0.050. Withdrawal replaces both structural supports by their mean. The image is already neutral, so the specialist preference of 0.150 contributes a fused advantage of 0.050. The correction requires no new positive image finding.
\par\medskip
\noindent\begin{tabularx}{\linewidth}{@{}lXXX@{}}\toprule
Run & BASE & InHoC & PostHoC \\
\midrule
0 & \caseold{non-glaucoma}\par 0.578 / 0.472 & \caseold{non-glaucoma}\par 0.556 / 0.494 & \caseupdate{glaucoma}\par 0.500 / 0.550 \\
1 & \caseold{non-glaucoma}\par 0.578 / 0.472 & \caseold{non-glaucoma}\par 0.556 / 0.494 & \caseupdate{glaucoma}\par 0.500 / 0.550 \\
2 & \caseold{non-glaucoma}\par 0.578 / 0.472 & \caseold{non-glaucoma}\par 0.556 / 0.494 & \caseupdate{glaucoma}\par 0.500 / 0.550 \\
\bottomrule\end{tabularx}\par\medskip
\noindent\textbf{Across repetitions.} All runs leave the image neutral and withdraw the structural preference. The referral finding and the executed revision are the same in each run.
\par\end{multicols}
\end{casepage}

\begin{casepage}
\subsection{BUSI}
\caseheading{Checking whether a dark region forms a mass}
\noindent\begin{minipage}[c]{.21\linewidth}\centering
\includegraphics[width=\linewidth,height=27mm,keepaspectratio]{BUS_b671f1ddd4260273.png}
\end{minipage}\hfill\begin{minipage}[c]{.76\linewidth}
\textbf{Case BUS\_b671f1ddd4260273.} Reference diagnosis normal.\par\smallskip
\textbf{Trajectory} \quad WRR \quad (wrong, right, right).\par\smallskip
The initial diagnosis is malignant. The key question is whether the elongated dark region forms a distinct lesion. On review its boundary blends into the surrounding tissue, weakening the case for malignancy.
\end{minipage}\par\medskip
\begin{multicols}{2}
\casestep{1. BASE evidence and fusion}
The specialist source favors malignancy, while the structured assessment favors normal tissue. BUS-CBM reports a non-oval shape score of 0.971 and a non-circumscribed margin score of 0.961 for its proposed target. These features depend on the target being a lesion. The image source initially assigns equal support to malignant and normal tissue.
\par
\noindent\textbf{Support order throughout this case} \quad \caseold{malignant} / \caseupdate{normal}.
\par\smallskip
\noindent\begin{tabularx}{\linewidth}{@{}lXXX@{}}\toprule
Source & BASE & InHoC & PostHoC \\
\midrule
Direct image & 0.450 / 0.450 & 0.100 / 0.500 & 0.100 / 0.500 \\
Structured & 0.250 / 0.617 & 0.250 / 0.617 & 0.250 / 0.617 \\
Specialist & 0.700 / 0.250 & 0.700 / 0.250 & 0.700 / 0.250 \\
\bottomrule\end{tabularx}\par\medskip
\casestep{2. The three conflicting CA readings}
CA 1 favors a benign lesion. CA 2 ties all three alternatives. CA 3 ties the lesion diagnoses ahead of normal tissue. Their disagreement concerns the presence of a mass as well as its morphology.
\par
\noindent\textbf{CA 1} \quad support 0.350 / 0.450, confidence 0.500 / 0.600.\par
\textit{malignant.} No distinct irregular, hypoechoic mass with posterior shadowing or spiculated margins is clearly evident. The absence of these classic malignant features weighs against malignancy, though image limitations prevent complete exclusion.\par
\textit{normal.} The image shows heterogeneous but largely organized tissue planes without an obvious discrete, well-defined mass. However, the image quality is limited, so a normal assessment is not fully certain.\par\smallskip
\noindent\textbf{CA 2} \quad support 0.500 / 0.500, confidence 0.500 / 0.500.\par
\textit{malignant.} No distinct hypoechoic mass with irregular margins or posterior acoustic shadowing is clearly identified to suggest malignancy, though image quality limits definitive exclusion.\par
\textit{normal.} No clearly defined, discrete mass with distinct margins is visible. However, the heterogeneous echotexture prevents confidently excluding a lesion.\par\smallskip
\noindent\textbf{CA 3} \quad support 0.500 / 0.400, confidence 0.500 / 0.500.\par
\textit{malignant.} There are irregular hypoechoic regions that could suggest malignancy, but without clear spiculation, posterior shadowing, or a defined mass boundary, the image is inconclusive rather than supportive.\par
\textit{normal.} No discrete, well-defined mass with clear margins is evident, but heterogeneous echotexture and irregular hypoechoic areas prevent confident exclusion of a lesion.\par\smallskip
\noindent\textbf{Full-vector CA leaders} \quad benign, normal + benign + malignant, benign + malignant.
\par
\casestep{3. InHoC finding and adjudication}
\noindent\textit{Recorded source-review finding.} In the upper portion of the image there is a horizontally elongated, relatively hypoechoic region with ill-defined, non-spiculated borders and no posterior acoustic shadowing. It blends gradually into surrounding echogenic fibroglandular tissue rather than forming a discrete circumscribed mass, and no irregular margins or shadowing are seen, so this favors normal heterogeneous tissue over a malignant lesion but does not fully exclude a subtle benign one.\par\smallskip
The reviewer traces the elongated region into the surrounding tissue and finds no clear shadow or spiculated margin. Raw supports for normal, benign and malignant are 0.550, 0.450 and 0.200. The nearest grades are 0.500, 0.500 and 0.100. This removes most of the image support for malignancy. The structured source now separates normal tissue from a benign lesion.
\par
\casestep{4. PostHoC evidence review}
One image-and-tool reading selects malignant and the other selects normal. The normal proposal is admissible because normal shares the highest direct image grade. The two proposals disagree, so the review retains the InHoC winner.
\par
\casestep{5. Executed update and result}
PostHoC retains the InHoC winner and all three active source vectors. Normal wins by 0.033 over benign in run 0. The direct reading helps by weakening an interpretation that assumed a physical lesion. The remaining sources distinguish the two alternatives tied on the image.
\par\medskip
\noindent\begin{tabularx}{\linewidth}{@{}lXXX@{}}\toprule
Run & BASE & InHoC & PostHoC \\
\midrule
0 & \caseold{malignant}\par 0.467 / 0.439 & \caseupdate{normal}\par 0.350 / 0.456 & \caseupdate{normal}\par 0.350 / 0.456 \\
1 & \caseold{malignant}\par 0.467 / 0.439 & \caseupdate{normal}\par 0.450 / 0.456 & \caseupdate{normal}\par 0.450 / 0.456 \\
2 & \caseold{malignant}\par 0.467 / 0.439 & \caseupdate{normal}\par 0.450 / 0.489 & \caseupdate{normal}\par 0.450 / 0.489 \\
\bottomrule\end{tabularx}\par\medskip
\noindent\textbf{Across repetitions.} The paired readings disagree in run 0 and both select normal in runs 1 and 2. All three reviews preserve the correction made by InHoC.
\par\end{multicols}
\end{casepage}
\begin{casepage}
\caseheading{A preserved uncertain reading reverses an overconfident source}
\noindent\begin{minipage}[c]{.21\linewidth}\centering
\includegraphics[width=\linewidth,height=27mm,keepaspectratio]{BUS_42683ee9877f60eb.png}
\end{minipage}\hfill\begin{minipage}[c]{.76\linewidth}
\textbf{Case BUS\_42683ee9877f60eb.} Reference diagnosis malignant.\par\smallskip
\textbf{Trajectory} \quad WWR \quad (wrong, wrong, right).\par\smallskip
The reference label is malignant. BASE selects benign, and InHoC further strengthens benign support from the smooth outline. PostHoC readers identify suspicious lesion-attributed findings and restore an earlier tied image interpretation. Re-fusion then selects malignant.
\end{minipage}\par\medskip
\begin{multicols}{2}
\casestep{1. BASE evidence and fusion}
Both direct and structured sources favor benign, citing an oval, wide lesion and relatively regular boundary. The structured mask has solidity 0.958, boundary irregularity 1.310, and height-to-width ratio approximately 0.720. The specialist source favors malignant. Its native cancer score is 0.897, with non-circumscribed margin 0.545, non-oval shape 0.568, and non-anechoic echo 0.999. The initial fused scores are close, with benign leading by 0.011.
\par
\noindent\textbf{Support order throughout this case} \quad \caseold{benign} / \caseupdate{malignant}.
\par\smallskip
\noindent\begin{tabularx}{\linewidth}{@{}lXXX@{}}\toprule
Source & BASE & InHoC & PostHoC \\
\midrule
Direct image & 0.567 / 0.450 & 0.900 / 0.100 & 0.500 / 0.500 \\
Structured & 0.650 / 0.317 & 0.650 / 0.317 & 0.650 / 0.317 \\
Specialist & 0.317 / 0.733 & 0.317 / 0.733 & 0.317 / 0.733 \\
\bottomrule\end{tabularx}\par\medskip
\casestep{2. The three conflicting CA readings}
CA 1 ties benign and malignant. CA 2 and CA 3 favor benign but acknowledge internal heterogeneity and partly indistinct margins. Benign is thus common to the three leading sets, while the strength of the malignant interpretation varies. The disagreement is about how much the apparently smooth outer shape should outweigh the suspicious internal and boundary findings.
\par
\noindent\textbf{CA 1} \quad support 0.500 / 0.500, confidence 0.600 / 0.600.\par
\textit{benign.} The central hypoechoic area appears somewhat circumscribed with relatively maintained architecture, which can be seen in benign lesions, but image clarity limits assessment of margins and posterior features.\par
\textit{malignant.} There is a heterogeneous hypoechoic lesion with indistinct borders and irregular internal echotexture, features that can suggest malignancy, but the image is too unclear to confirm suspicious characteristics.\par\smallskip
\noindent\textbf{CA 2} \quad support 0.600 / 0.450, confidence 0.550 / 0.500.\par
\textit{benign.} The central lesion appears somewhat circumscribed and oval with relatively smooth margins, features that favor a benign process, though image quality and internal heterogeneity limit certainty.\par
\textit{malignant.} The lesion is hypoechoic with heterogeneous internal echoes and indistinct margins in areas, features that can be seen with malignancy, but no clear spiculation or posterior shadowing is definitively evident.\par\smallskip
\noindent\textbf{CA 3} \quad support 0.600 / 0.400, confidence 0.600 / 0.600.\par
\textit{benign.} The mass appears circumscribed and oval with a horizontal orientation and relatively homogeneous echotexture, features that favor a benign lesion, although the image quality limits assessment of margins.\par
\textit{malignant.} The mass is hypoechoic and somewhat irregular in outline. Without clear demonstration of circumscribed margins or benign features like a thin capsule, malignancy cannot be excluded.\par\smallskip
\noindent\textbf{Full-vector CA leaders} \quad benign + malignant, benign, benign.
\par
\casestep{3. InHoC finding and adjudication}
\noindent\textit{Recorded source-review finding.} In the original image the central hypoechoic structure is roughly oval and wider-than-tall (horizontal orientation) with a relatively well-defined, smooth superior and lateral margin and fairly uniform internal echoes. No spiculation, posterior shadowing, or architectural distortion is visible, so the indistinct/heterogeneous description is not confirmed and the morphology favors a circumscribed benign-appearing mass over a suspicious one.\par\smallskip
The reviewer describes a wider-than-tall mass with a relatively smooth upper boundary. It assigns benign 0.700, malignant 0.350 and normal 0.100. Benign is the unique common leader and the sole leader after grading. The canonical rule strengthens this preference to 0.900 against 0.100 for malignant. The fused benign advantage increases to 0.239.
\par
\casestep{4. PostHoC evidence review}
Both image-and-tool readings select malignant. The specialist cancer score of 0.897 and the relatively regular mask illustrate the competing evidence. The two proposals agree, so PostHoC tests the recorded options for a path to malignancy. Direct CA 1 preserves support for a mass while assigning equal weight to the two lesion types.
\par
\casestep{5. Executed update and result}
PostHoC restores direct image CA 1. The displayed source supports move from 0.900 / 0.100 to 0.500 / 0.500. The reference diagnosis moves from a deficit of 0.239 to an advantage of 0.028. Retaining the original CA history allows PostHoC to undo an overconfident source adjudication. Restoring direct CA 1 removes the strong benign preference, allowing the unchanged structured and specialist evidence to determine the final malignant diagnosis.
\par\medskip
\noindent\begin{tabularx}{\linewidth}{@{}lXXX@{}}\toprule
Run & BASE & InHoC & PostHoC \\
\midrule
0 & \caseold{benign}\par 0.511 / 0.500 & \caseold{benign}\par 0.622 / 0.383 & \caseupdate{malignant}\par 0.489 / 0.517 \\
1 & \caseold{benign}\par 0.511 / 0.500 & \caseold{benign}\par 0.622 / 0.383 & \caseupdate{malignant}\par 0.489 / 0.517 \\
2 & \caseold{benign}\par 0.511 / 0.500 & \caseold{benign}\par 0.622 / 0.383 & \caseupdate{malignant}\par 0.489 / 0.517 \\
\bottomrule\end{tabularx}\par\medskip
\noindent\textbf{Across repetitions.} The stage scores, WWR trajectory, two malignant reader proposals, and restoration of direct CA 1 recur in all three runs.
\par\end{multicols}
\end{casepage}

\begin{casepage}
\subsection{HAM10000}
\caseheading{Neutralizing an ambiguous structural reading reveals the specialist preference}
\noindent\begin{minipage}[c]{.21\linewidth}\centering
\includegraphics[width=\linewidth,height=27mm,keepaspectratio]{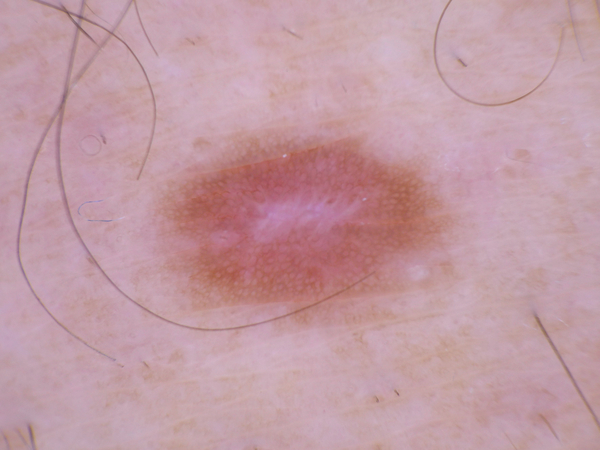}
\end{minipage}\hfill\begin{minipage}[c]{.76\linewidth}
\textbf{Case ISIC\_0024845.} Reference diagnosis DF.\par\smallskip
\textbf{Trajectory} \quad WRR \quad (wrong, right, right).\par\smallskip
The source readings disagree about a central pale area. The structured review leaves several explanations open. Neutralizing this source removes a preference for BKL and allows the specialist evidence for DF to prevail.
\end{minipage}\par\medskip
\begin{multicols}{2}
\casestep{1. BASE evidence and fusion}
The direct and structured sources initially favor BKL over DF. The specialist source favors DF with support 0.717, compared with 0.400 for BKL, but cannot overcome the other two sources. The disputed structured observations include a central white zone, peripheral brown pigment, and a network pattern. MAKE concept scores include pigment network 0.970, dots and globules 0.990, white 0.940, brown 0.940, and vascular structures 0.820.
\par
\noindent\textbf{Support order throughout this case} \quad \caseold{BKL} / \caseupdate{DF}.
\par\smallskip
\noindent\begin{tabularx}{\linewidth}{@{}lXXX@{}}\toprule
Source & BASE & InHoC & PostHoC \\
\midrule
Direct image & 0.667 / 0.450 & 0.667 / 0.450 & 0.667 / 0.450 \\
Structured & 0.583 / 0.383 & 0.500 / 0.500 & 0.500 / 0.500 \\
Specialist & 0.400 / 0.717 & 0.400 / 0.717 & 0.400 / 0.717 \\
\bottomrule\end{tabularx}\par\medskip
\casestep{2. The three conflicting CA readings}
CA 1 and CA 3 interpret the pale center as scar-like or regressive change compatible with BKL. Both also describe the central white patch with peripheral pigment as compatible with DF. CA 2 instead prioritizes the regular network and symmetry, ranks NV first, and gives DF low support because a firm papule or dimple sign is unavailable. None ranks DF first, although the relevant scar-like morphology is already present in their explanations.
\par
\noindent\textbf{CA 1} \quad support 0.600 / 0.450, confidence 0.550 / 0.500.\par
\textit{BKL.} Well-circumscribed brown patch with central white scarring-like area and no atypical network is compatible with a benign keratosis-like lesion such as a seborrheic keratosis or lichen-planus-like keratosis undergoing regression.\par
\textit{DF.} Central white scar-like area with surrounding pigment (a 'pink-white center with peripheral pigment ring') can be seen in dermatofibroma, though a dimple sign or overlying collagenous network is not clearly visible.\par\smallskip
\noindent\textbf{CA 2} \quad support 0.450 / 0.250, confidence 0.500 / 0.500.\par
\textit{BKL.} Central white/hypopigmented area with surrounding brown pigmentation and mild scale is seen in benign keratosis-like lesions (seborrheic keratosis/lentigo), but no clear comedo-like openings or milia cysts are evident.\par
\textit{DF.} Central white scar-like area with peripheral pigment can occur in dermatofibroma, but the lesion lacks a typical dimpling/firm papule appearance and the overall morphology is more patch-like.\par\smallskip
\noindent\textbf{CA 3} \quad support 0.700 / 0.450, confidence 0.600 / 0.450.\par
\textit{BKL.} Well-circumscribed brown patch with central white hypopigmentation/scar-like area, consistent with a benign keratosis or lichen planus-like keratosis. No atypical network or blue-white veil.\par
\textit{DF.} Central scar-like white area with surrounding pigmentation is a classic dermatofibroma pattern (central white patch, peripheral pigment network), though the network is not clearly visible.\par\smallskip
\noindent\textbf{Full-vector CA leaders} \quad BKL, NV, BKL.
\par
\casestep{3. InHoC finding and adjudication}
\noindent\textit{Recorded source-review finding.} The disputed point is the central pale zone: is it a regression/scar-like center within a melanocytic lesion (favors nv or mel), or a keratotic/actinic white area (favors bkl/akiec)? The most credible rival reading is a benign keratosis-like lesion with central hypopigmentation, since the MAKE record shows high white (0.94) and brown hyperpigmentation (0.937) with only moderate regression structures (0.54) and low blue-white veil (0.108). Against that, the image shows a fairly symmetric, well-circumscribed brown ring with a regular-looking pigment network (0.967) and dots/globules (0.987) — a pattern that fits a melanocytic nevus with central scarring/regression better than a seborrheic keratosis, which would more typically show comedo-like openings or milia cysts (cyst 0.65 is only moderate and not corroborated by visible structure). The strongest observation for the nevus reading is the uniform, symmetric network distribution. The strongest against it is the central white/pink zone, which is somewhat atypical for a simple nevus but is compatible with regression or a halo-type change. For melanoma, the symmetric architecture and absent blue-white veil argue against it despite network/dots being present. BCC, vasc, akiec, and df lack their positive signature structures (arborizing vessels, lacunae, scale/annular openings, dimple sign) on this source. Positive fact still unresolved: whether the central white area is true regression versus keratotic scale, which would need polarized/clinical correlation.\par\smallskip
The reviewer gives NV 0.600 and four alternatives, including BKL and DF, 0.500. The interpretation of the pale center remains unresolved. The neutrality rule assigns 0.500 to every class, removing the original 0.200 structural advantage for BKL over DF. This changes their fused difference by 0.067 in favor of DF.
\par
\casestep{4. PostHoC evidence review}
The native single-image DermFM ranking also leads with DF. The saved PostHoC decision uses this specialist proposal. Because the proposal already matches the InHoC winner, there is no source edit and no additional model-reader response for this example. The full InHoC evidence state is retained.
\par
\casestep{5. Executed update and result}
PostHoC retains the InHoC winner and all three active source vectors. The specialist favors DF over BKL by 0.317, exceeding the image preference for BKL by 0.100. With a neutral structural vector, equal-source averaging gives DF a 0.033 advantage. The reviewer need not select DF directly for this correction to occur.
\par\medskip
\noindent\begin{tabularx}{\linewidth}{@{}lXXX@{}}\toprule
Run & BASE & InHoC & PostHoC \\
\midrule
0 & \caseold{BKL}\par 0.550 / 0.517 & \caseupdate{DF}\par 0.522 / 0.556 & \caseupdate{DF}\par 0.522 / 0.556 \\
1 & \caseold{BKL}\par 0.550 / 0.517 & \caseupdate{DF}\par 0.522 / 0.556 & \caseupdate{DF}\par 0.522 / 0.556 \\
2 & \caseold{BKL}\par 0.550 / 0.517 & \caseupdate{DF}\par 0.522 / 0.556 & \caseupdate{DF}\par 0.522 / 0.556 \\
\bottomrule\end{tabularx}\par\medskip
\noindent\textbf{Across repetitions.} The structured vector is neutral in all three runs. DF leads BKL by 0.033 at both review stages in each run.
\par\end{multicols}
\end{casepage}
\begin{casepage}
\caseheading{A rank-blind reading supports a nevus despite the specialist ranking}
\noindent\begin{minipage}[c]{.21\linewidth}\centering
\includegraphics[width=\linewidth,height=27mm,keepaspectratio]{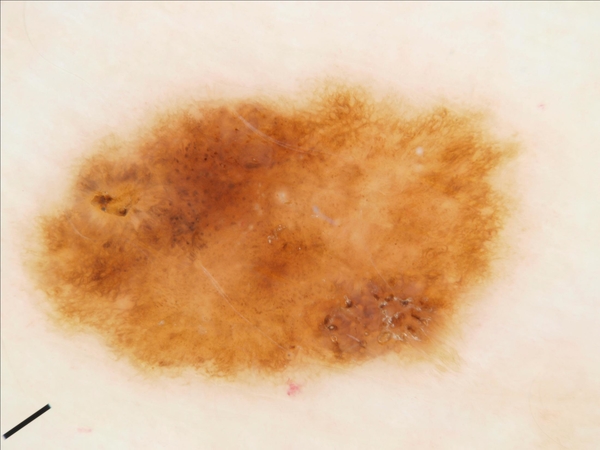}
\end{minipage}\hfill\begin{minipage}[c]{.76\linewidth}
\textbf{Case ISIC\_0029075.} Reference diagnosis NV.\par\smallskip
\textbf{Trajectory} \quad WWR \quad (wrong, wrong, right).\par\smallskip
The classifier favors melanoma. The disputed image contains a reticular pattern and a focal cluster of light structures. The rank-blind and structured assessments support a nevus, and a stored interpretation supplies the necessary change.
\end{minipage}\par\medskip
\begin{multicols}{2}
\casestep{1. BASE evidence and fusion}
DermFM ranks MEL first with a cosine score of 0.279, followed by NV at 0.197. The specialist source favors MEL by 0.250 and the structured source favors NV by 0.200. The image source gives MEL a slight additional advantage.
\par
\noindent\textbf{Support order throughout this case} \quad \caseold{MEL} / \caseupdate{NV}.
\par\smallskip
\noindent\begin{tabularx}{\linewidth}{@{}lXXX@{}}\toprule
Source & BASE & InHoC & PostHoC \\
\midrule
Direct image & 0.633 / 0.600 & 0.500 / 0.500 & 0.500 / 0.500 \\
Structured & 0.550 / 0.750 & 0.550 / 0.750 & 0.500 / 0.800 \\
Specialist & 0.800 / 0.550 & 0.800 / 0.550 & 0.800 / 0.550 \\
\bottomrule\end{tabularx}\par\medskip
\casestep{2. The three conflicting CA readings}
CA 1 favors NV, while CA 2 and CA 3 favor MEL. The competing interpretations concern the organization of the network and whether focal variation indicates atypia.
\par
\noindent\textbf{CA 1} \quad support 0.550 / 0.600, confidence 0.700 / 0.700.\par
\textit{MEL.} Asymmetry in color and structure, patchy darker areas, and an irregular reticular network are present, which are melanoma-compatible features, though no overt ulceration, blue-white veil, or atypical vessels are seen.\par
\textit{NV.} Overall a fairly symmetric, uniformly brown lesion with a pigment network pattern is compatible with a melanocytic nevus. However, mild structural asymmetry keeps melanoma in consideration.\par\smallskip
\noindent\textbf{CA 2} \quad support 0.650 / 0.600, confidence 0.700 / 0.700.\par
\textit{MEL.} Irregular, asymmetric pigmentation with heterogeneous brown tones, focal dark dots, and an uneven reticular network are features concerning for melanoma, though no definitive blue-white structures are seen.\par
\textit{NV.} Presence of a pigment network with relatively uniform light-brown pigmentation supports a benign melanocytic nevus, but asymmetry and color variegation keep melanoma in consideration.\par\smallskip
\noindent\textbf{CA 3} \quad support 0.700 / 0.600, confidence 0.700 / 0.700.\par
\textit{MEL.} The lesion shows an irregular, asymmetric pigmented pattern with a diffuse brown reticular network, color variegation (light tan to dark brown/black), and focal atypical structures, features that raise concern for melanoma.\par
\textit{NV.} The lesion displays a recognizable pigment network and overall pigmented, somewhat symmetric appearance consistent with a melanocytic nevus, though the color variegation and focal atypical features require caution.\par\smallskip
\noindent\textbf{Full-vector CA leaders} \quad NV, MEL, MEL.
\par
\casestep{3. InHoC finding and adjudication}
\noindent\textit{Recorded source-review finding.} The disputed point is whether the focal cluster of small whitish-gray to light-brown raised structures in the lower-right of the lesion (visible as a distinct nodular/granular patch) represents milia-like cysts/comedo openings favoring a benign keratosis-like lesion, versus atypical pigmented structures favoring melanoma. The most credible rival reading is CA3's pigmented BCC interpretation of that same cluster. On the actual image, the cluster reads as small, discrete, light-colored (whitish/tan) globular structures sitting within otherwise brown reticular pigment — morphology closer to milia-like cysts/keratotic plugs than to blue-gray ovoid nests or arborizing vessels of BCC. No ulceration, leaf-like structures, or arborizing vessels are seen anywhere. Against melanoma: the lesion overall is fairly symmetric with a regular, diffuse reticular network and only mild color variegation, with no blue-white veil, regression, or markedly atypical network. For melanoma: there is genuine asymmetry of pigment density (darker upper-left, lighter center) and focal darker dots. Positive fact still unresolved: whether the lower-right cluster is truly keratotic (SK-type) or pigmented-nested (BCC-type) cannot be settled definitively at this resolution, but its light color and the absence of classic BCC vascular/structural signs modestly favor the keratotic reading. The reticular architecture positively disfavors AKIEC, DF (no central scar-like zone), and vascular lesion (no lacunae/red-blue clods).\par\smallskip
The direct reviewer assigns 0.600 to each of BKL, MEL and NV. Several explanations remain plausible, so the direct vector becomes neutral. The remaining specialist and structured preferences leave MEL ahead by 0.017.
\par
\casestep{4. PostHoC evidence review}
Both rank-blind readings select NV. The two image-and-tool assessments also select NV, although both readings restricted to the feasible diagnoses select MEL. Structured support is 0.750 for NV and 0.550 for MEL. NV therefore satisfies the corroboration rule.
\par
\casestep{5. Executed update and result}
PostHoC restores structured CA 2. The displayed source supports move from 0.550 / 0.750 to 0.500 / 0.800. The reference diagnosis moves from a deficit of 0.017 to an advantage of 0.017. The stored interpretation raises NV by 0.050 and lowers MEL by 0.050. Dividing this change in relative support by three gives a 0.033 shift, enough to reverse the initial InHoC preference without modifying the specialist.
\par\medskip
\noindent\begin{tabularx}{\linewidth}{@{}lXXX@{}}\toprule
Run & BASE & InHoC & PostHoC \\
\midrule
0 & \caseold{MEL}\par 0.661 / 0.633 & \caseold{MEL}\par 0.617 / 0.600 & \caseupdate{NV}\par 0.600 / 0.617 \\
1 & \caseold{MEL}\par 0.661 / 0.633 & \caseold{MEL}\par 0.617 / 0.600 & \caseupdate{NV}\par 0.600 / 0.617 \\
2 & \caseold{MEL}\par 0.661 / 0.633 & \caseold{MEL}\par 0.650 / 0.633 & \caseupdate{NV}\par 0.633 / 0.650 \\
\bottomrule\end{tabularx}\par\medskip
\noindent\textbf{Across repetitions.} Both masked readings choose NV in runs 0 and 1. In run 2 they split, but NV also appears in an image-and-tool reading and remains the only corroborated alternative to MEL. All three runs restore structured CA 2.
\par\end{multicols}
\end{casepage}

\section{Paired uncertainty and source-level comparisons}
\label{app:paired-results}
\setcounter{table}{0}
\noindent\textbf{Review configuration.} We adapted prompts to each instrument's outputs and refined the review rules on the evaluation cohorts.
\begin{table}[H]
\centering
\caption{\revision{Mean differences and paired 95\% group-and-run bootstrap intervals (pp). The 20,000 draws resample image-hash groups for REFUGE2 and BUSI, lesion groups for HAM10000, and run indices jointly.}}
\label{tab:intervals}
\small
\setlength{\tabcolsep}{2pt}
\renewcommand{\arraystretch}{1.1}
\begin{tabular*}{\linewidth}{@{\extracolsep{\fill}}llrr@{}}
\toprule
Task & Contrast & Difference & 95\% CI \\
\midrule
REFUGE2 & InHoC vs. BASE & $+7.641$ & $[+1.829,+14.394]$ \\
 & PostHoC vs. InHoC & $+1.861$ & $[+0.000,+4.425]$ \\
 & PostHoC vs. BASE & $+9.502$ & $[+3.372,+16.542]$ \\
\addlinespace
BUSI & InHoC vs. BASE & $+2.358$ & $[+0.504,+4.303]$ \\
 & PostHoC vs. InHoC & $+2.906$ & $[+0.871,+5.080]$ \\
 & PostHoC vs. BASE & $+5.264$ & $[+2.634,+7.988]$ \\
\addlinespace
HAM10000 & InHoC vs. BASE & $+6.468$ & $[+4.031,+8.982]$ \\
 & PostHoC vs. InHoC & $+7.720$ & $[+5.414,+10.191]$ \\
 & PostHoC vs. BASE & $+14.189$ & $[+11.042,+17.450]$ \\
\addlinespace
\bottomrule
\end{tabular*}
\end{table}

\begin{table}[H]
\centering
\caption{\revision{Individual BASE sources use the mean CA supports from that source alone. The strongest comparator also includes the native task-specific model. The final column shows the PostHoC gain over this fixed comparator and its paired 95\% interval in pp.}}
\label{tab:sources}
\small
\setlength{\tabcolsep}{2pt}
\renewcommand{\arraystretch}{1.1}
\begin{tabular*}{\linewidth}{@{\extracolsep{\fill}}lrrrrrr@{}}
\toprule
Task & Image & Structured & Specialist & Strongest & PostHoC & Gain [95\% CI] \\
\midrule
REFUGE2 & 0.410 & 0.470 & 0.667 & 0.667 & 0.717 & $+5.057\;[+0.991,+9.512]$ \\
BUSI & 0.661 & 0.685 & 0.653 & 0.685 & 0.761 & $+7.630\;[+4.350,+11.066]$ \\
HAM10000 & 0.455 & 0.513 & 0.778 & 0.786 & 0.809 & $+2.295\;[+0.723,+3.958]$ \\
\bottomrule
\end{tabular*}
\end{table}

\end{document}